\documentclass[11pt,a4paper]{article}
\usepackage{tango-report}
\renewcommand{\ReportTitle}{Tango-Realtime-36B}
\renewcommand{\ReportCoverTitle}{Tango-Realtime}
\newcommand{\EvaluatedModel}{Tango-Realtime-Lite}
\renewcommand{\ReportSubtitle}{Adapting Turn-Based Models to Full-Duplex Streaming Interaction}
\renewcommand{\ReportAuthors}{Today Lab}

\renewcommand{\ReportURL}{https://tango.today.ai/}
\renewcommand{\ReportURLLabel}{https://tango.today.ai/}

\hypersetup{pdftitle={\ReportCoverTitle: \ReportSubtitle},pdfauthor={Mengze Hong, Brian Li, Hongyu Shan, Ethan Liu, Liang Zhu, Aaron Zecheng Qiu, Minlong Peng, Xianjie Wu, Chengzhi Wang, Zhanghao Hu, Jiawei Zhou, Robin Zhou, Jessica Zhang, Yuansong Wang, Yulong Zhang, Yufei Xu, Jing Zhang, Lin Gui, Di Liang, Haoran Huang}}

\newcommand{\ReportAbstract}{%
Human interaction is inherently streaming and always-on, yet most strong omnimodal models remain turn-based, and single-sequence streaming protocols interleave observations with reply tokens in ways that disrupt generation and shift the base output distribution. We present \textbf{\ReportTitle{}} and \textbf{\EvaluatedModel{}} (9B), rapidly adapting turn-based backbones to full-duplex audiovisual interaction. Under shared parameters, our \emph{dual-branch protocol} separates streaming decisions from continuous generation: the decision branch monitors incoming audio, video, and committed text each tick to stay silent, speak, break, or delegate, while the output branch decodes uninterrupted replies from the onset context and syncs committed text back to the main history. We pair this protocol with a four-stage dual-simulator data pipeline (combining text sources, real media, speech/video synthesis, and turn-level review) and joint dual-branch training. Across ten benchmarks and 80 scripted human evaluations, Tango-36B scores 83.46\% on Daily-Omni versus 79.78\% for Qwen3.8-Omni-Flash-Realtime. On MMAU-Pro, it scores 66.66 versus 64.22 for Qwen. Its FDB v3 tool-selection F1 reaches 96.73, ahead of Qwen (91.80) and Gemini 3.8 Live (88.10). On OmniInteract, Tango and Lite score 53.79 and 45.29 IA-QTF1, respectively, versus 43.14 for Qwen and 42.97 for Gemini, along with a mean interaction-experience rating of 3.39 compared with 3.31 for Qwen. These empirical results support a promising technical roadmap for developing future interaction models.
}

\begin{document}
\maketitle
% Cover chart. See README.md for score selection.
\par\vspace{4mm}
\noindent\begin{minipage}{\linewidth}
\centering
\makebox[\linewidth][c]{%
  \includegraphics[width=\linewidth]{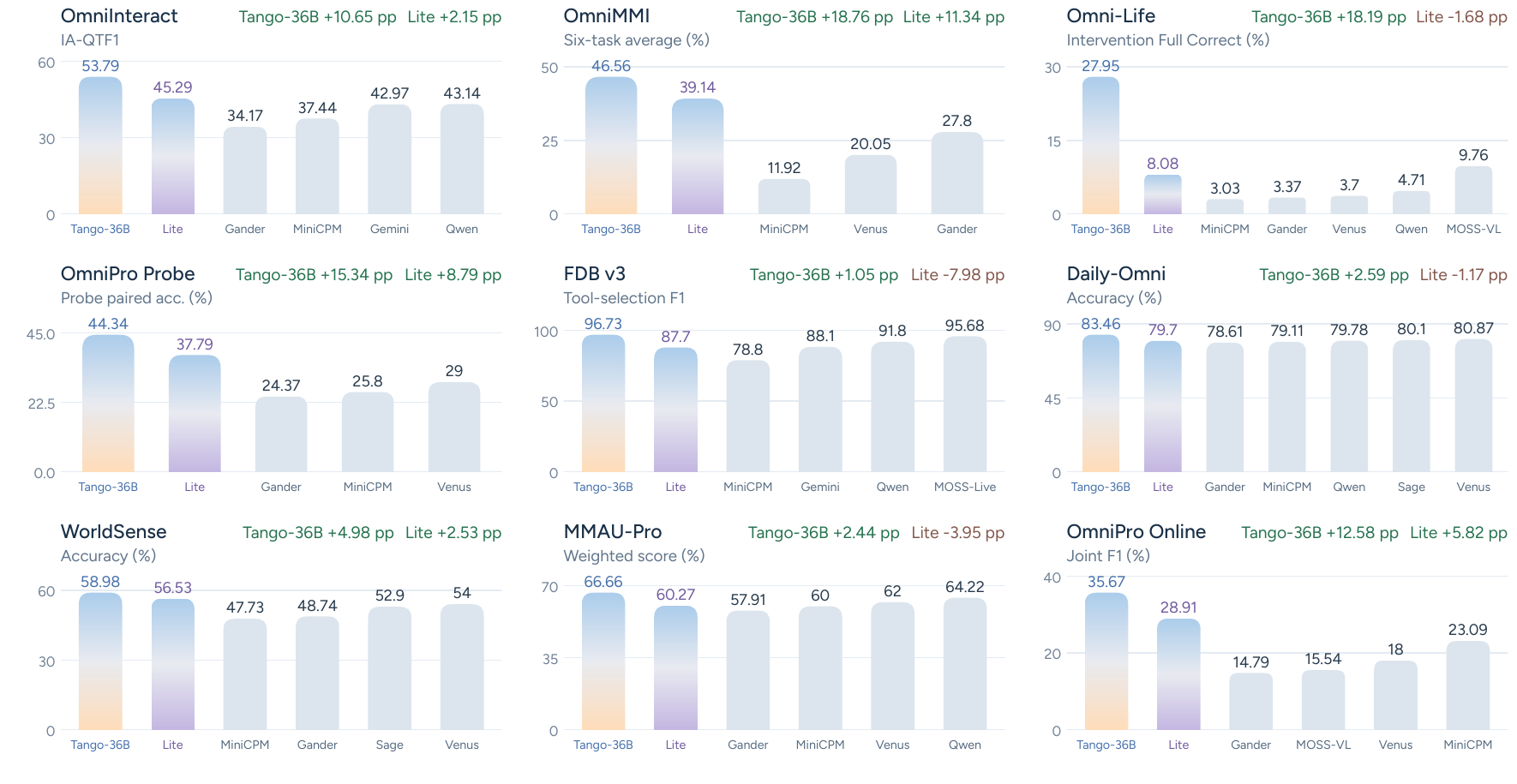}%
}\par
\captionsetup{skip=0pt}
\captionof{figure}{Performance comparison of Tango-36B and Lite against baselines on nine benchmarks.}
\label{fig:leaderboard}
\end{minipage}\par

\section{Introduction}\label{sec:introduction}

Recent progress in foundation models has focused predominantly on breakthroughs in intelligence~\citep{qwen3,gpt4,kimik2,gemini15}, expanding knowledge, reasoning, and single-turn problem solving, while the interaction paradigm itself has remained largely turn-based. Yet humans themselves are inherently \emph{always-on}: in everyday life, we continuously perceive our surroundings, listen while speaking, absorb brief backchannels, adapt instantly to mid-sentence interruptions, and speak up proactively when a visual scene demands attention. EgoLife illustrates the setting. Its participants wore cameras through everyday conversations and activities, capturing the context that a wearable assistant would encounter over a day~\citep{yang2025egolife}. As AI assistants move from desktop chatboxes into wearables, smart cockpits, embodied devices, and live voice services, waiting for silence detection and a complete reply before speaking again becomes a fundamental barrier to natural use. Full-duplex audiovisual models bridge this gap by bringing an always-on interaction paradigm to AI, listening, watching, and speaking simultaneously while delegating external tasks asynchronously without stalling the conversation. Delivering this frictionless, human-like interaction experience is decisive in high-contact scenarios such as hands-free personal assistance (e.g., pedestrian hazard alerts and on-site guidance), in-vehicle companions, live tutoring, collaborative meetings, and real-time technical support. Looking ahead, always-on full-duplex AI stands to reshape the service economy, transforming customer service, education, healthcare companionship, and field operations from rigid, query-driven workflows into scalable, continuous real-time services.

Training a native full-duplex audiovisual model from scratch at the scale required for strong multimodal reasoning is prohibitively expensive. Existing omnimodal backbones already combine audiovisual comprehension with fluent generation. The Qwen3-Omni report, for example, evaluates one model across 36 audio and audiovisual benchmarks~\citep{xu2025qwen3omni}. A practical path to deployment is therefore to \emph{rapidly adapt} strong turn-based models into full-duplex streaming assistants. Recent streaming protocols~\citep{cui2026minicpm,orantqing2026gander,antgroup2026venus} attempt this by interleaving incoming multimodal observations and per-window control tokens directly with reply tokens in a single sequence. However, inserting new observations between tokens of an ongoing sentence breaks continuous generation and shifts the next-token distribution away from the base turn-based model, inflating adaptation cost and risking degradation of core understanding and reasoning abilities. This raises a central design question: \emph{how to rapidly adapt a turn-based model to low-latency full-duplex interaction while preserving its original generation distribution and multimodal comprehension?}

We address this question with \textbf{\ReportTitle{}} and \textbf{\EvaluatedModel{}} (9B), both built around a \emph{dual-branch full-duplex interaction protocol} (Section~\ref{sec:overview}). Rather than relying solely on a single interleaved streaming sequence for both control and generation, our protocol decouples interaction control from continuous reply generation under shared model parameters. A \emph{streaming decision branch} runs on discrete ticks over the live multimodal history, comprising incoming audio, video, backfilled committed text, and arrived tool messages, and emits control decisions (\texttt{silent}, \texttt{break}, a decision to speak, or \texttt{delegate}). When reply begins, a separate \emph{output branch} freezes the onset history snapshot and decodes uninterruptedly until completion or interruption, while per-tick history commitment merges committed fragments back into the main context history and discards uncommitted draft tails upon a \texttt{break}. The output branch thus follows the autoregressive decoding pattern of the turn-based backbone. The foreground model can also delegate work to a background executor and update the request while execution is in progress. These mechanisms enable existing turn-based models to support natural full-duplex interaction and asynchronous task execution.

Enabling rapid adaptation under this protocol also requires training data that captures real full-duplex dynamics without introducing causality leaks or train--inference mismatch. To this end, we develop a four-stage \emph{dual-simulator data construction pipeline} and a \emph{joint dual-branch training strategy} (Section~\ref{sec:training}). The pipeline combines multi-source text materials with real audio and audiovisual recordings in a multi-turn simulation loop driven by an action sampler, user and assistant simulators, and an asynchronous background delegate simulator. Every turn passes through content, context, timing, and delegation review before only valid history is committed, followed by post-conversation speech synthesis (TTS), video synthesis and synchronization, and tick-level timing verification. Using these aligned trajectories alongside general multimodal understanding data, we jointly train both branches under shared parameters, upweighting speech onset and state transitions on the decision branch while applying standard autoregressive supervision on the frozen-snapshot output branch.

We evaluate our systems across ten benchmark families spanning multimodal understanding, full-duplex interaction timing, and asynchronous tool delegation (Figure~\ref{fig:leaderboard}; Section~\ref{sec:evaluation}). On audiovisual and audio understanding, \ReportTitle{} achieves the strongest listed streaming scores on Daily-Omni (83.46\%), WorldSense (58.98\%), and MMAU-Pro (66.66). On full-duplex interaction, \ReportTitle{} achieves 53.79 IA-QTF1 on OmniInteract, while \EvaluatedModel{} also leads the comparison (45.29 IA-QTF1 versus 43.14 for Qwen), with gains over Gander of 24.58 points on proactive questions and 30.48 points on nested questions. On Full-Duplex-Bench v3, \ReportTitle{} achieves 96.73 tool-selection F1 and passes 49 of 100 requests under strict scoring, underscoring the need to measure tool choice and end-to-end completion separately. To complement offline metrics with human-perceived interaction quality, our human evaluation further covers 80 scripted voice and video interactions across 34 capability tags, including 51 that combine understanding and interaction control. The results suggest that the model can interact fluently with humans, receiving a mean human rating of 3.39 out of 4, compared with 3.31 for Qwen3.8-Omni-Flash-Realtime.

\subsection*{Contributions}

\begin{enumerate}[leftmargin=*,itemsep=4pt,topsep=3pt]
\item \textbf{Dual-branch full-duplex protocol for rapid adaptation.} By decoupling per-tick streaming control from uninterrupted generation on frozen onset snapshots, our protocol upgrades existing turn-based backbones to responsive full-duplex assistants, preserving the continuous autoregressive decoding path of each response while enabling real-time streaming decisions, natural interruption handling, and plug-and-play asynchronous collaboration with modular background agent harnesses (Section~\ref{sec:overview}).

\item \textbf{Scalable data synthesis and joint dual-branch training.} Our four-stage dual-simulator pipeline overcomes the scarcity and causality pitfalls of full-duplex data by combining real media with controlled speech/video synthesis, turn-level review, and valid-history commitment; paired with shared-parameter dual-branch training, it trains the adapted models on interaction control alongside general multimodal understanding (Section~\ref{sec:training}).

\item \textbf{Strong full-duplex performance across model scales and human evaluation.} Validated on both \ReportTitle{} and \EvaluatedModel{} (9B), our approach achieves leading performance on Daily-Omni (83.46\%), WorldSense (58.98\%), MMAU-Pro (66.66), and FDB v3 tool-selection F1 (96.73), outperforms Qwen and Gemini on OmniInteract (53.79 and 45.29), and substantially surpasses the strongest baseline on Omni-Life intervention success (27.95\% vs.\ 9.76\%), with complementary human evaluations further demonstrating its ability to deliver a competitive real-time interaction experience (Section~\ref{sec:evaluation}).
\end{enumerate}

\section{Full-Duplex Interaction Protocol}\label{sec:overview}

Our goal is to adapt an existing turn-based interaction system to full-duplex conversation quickly. In turn-based generation, the user finishes a turn, and the assistant generates a reply token by token, conditioned on the conversation at reply onset and the text it has generated so far~\citep{zhang2020dialogpt}. Some streaming protocols instead alternate incoming observations with short spans of reply text~\citep{cui2026minicpm,orantqing2026gander}. A sentence can then begin under one set of observations and continue under another. How can we preserve the ability to develop a coherent reply across a full turn while also letting the assistant hear a correction and act on it mid-sentence?

As illustrated in Figure~\ref{fig:architecture}, we decouple interaction control from continuous generation into two coordinated branches. The streaming decision branch follows the live conversation. When it decides to begin a reply, it opens an output branch from a snapshot of its current conversation history. The output branch uses the turn-based generator to continue the reply across input windows and writes each committed fragment back to the decision history. At each subsequent input step, the decision branch uses the latest observations and the committed reply prefix to decide whether to continue speaking or yield the floor.

\definecolor{MethodBlue}{HTML}{E4F0FB}
\definecolor{MethodOrange}{HTML}{FCEAD7}
\definecolor{MethodInk}{HTML}{263B4D}
\definecolor{MethodLine}{HTML}{71899D}
\definecolor{MethodRule}{HTML}{DCE5ED}
\definecolor{MethodAccentBlue}{HTML}{47769B}
\definecolor{MethodAccentOrange}{HTML}{A4653D}
\definecolor{MethodGreen}{HTML}{C8E6C9}
\definecolor{MethodAccentGreen}{HTML}{388E3C}
\tikzset{method arrow/.style={
  -{Stealth[length=1.35mm,width=1.05mm]},line width=.68pt,line cap=round,
  shorten <=.25mm,shorten >=.28mm
}}

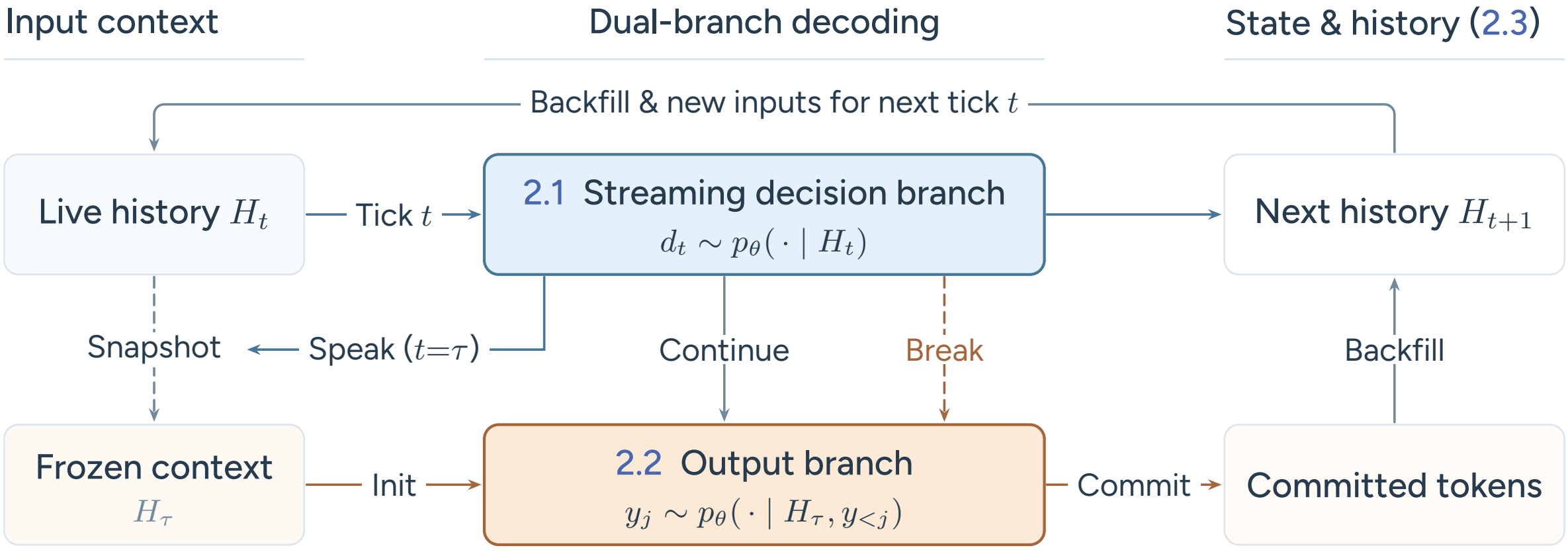
\begin{figure}[!t]
\centering
\begin{tikzpicture}[
  x=1mm,y=1mm,>=Stealth,font=\sffamily\footnotesize,text=MethodInk,
  heading/.style={anchor=center,font=\sffamily\bfseries\small,inner sep=0pt},
  sub/.style={anchor=center,font=\sffamily\footnotesize,inner sep=0pt},
  act/.style={font=\sffamily\footnotesize,fill=white,inner xsep=.9mm,inner ysep=.3mm},
  flow/.style={method arrow},
  box/.style={rounded corners=1.45mm,line width=.5pt}
]
% Compact noun boxes; actions sit on the arrows. Width 0..156mm.
\node[heading,anchor=west] at (0,-2) {Input context};
\node[heading,anchor=center] at (76,-2) {Dual-branch decoding};
\node[heading,anchor=west] at (122,-2) {State \& history (\ref{sec:commit-history})};
\draw[MethodRule,line width=.6pt] (0,-5.5)--(30,-5.5) (48,-5.5)--(104,-5.5) (122,-5.5)--(156,-5.5);

% Left column: state/context boxes.
\path[box,draw=MethodRule,fill=MethodBlue!26] (0,-15) rectangle (30,-27);
\node[heading] at (15,-21) {Live history \(H_t\)};
\path[box,draw=MethodRule,fill=MethodOrange!30] (0,-42) rectangle (30,-54);
\node[heading] at (15,-46.2) {Frozen context};
\node[sub,text=MethodLine] at (15,-50.8) {\(H_\tau\)};

% Middle column: Decision branch and output branch.
\path[box,draw=MethodAccentBlue,line width=.8pt,fill=MethodBlue] (48,-15) rectangle (104,-27);
\node[heading] at (76,-19.1) {\ref{sec:stream-decision}\enspace Streaming decision branch};
\node[sub] at (76,-23.9) {\(d_t \sim p_\theta(\,\cdot \mid H_t)\)};

\path[box,draw=MethodAccentOrange,line width=.8pt,fill=MethodOrange] (48,-42) rectangle (104,-54);
\node[heading] at (76,-46.1) {\ref{sec:continuous-output}\enspace Output branch};
\node[sub] at (76,-50.9) {\(y_j \sim p_\theta(\,\cdot \mid H_\tau, y_{<j})\)};

% Right column: History and backfill targets.
\path[box,draw=MethodRule,fill=white] (122,-15) rectangle (156,-27);
\node[heading] at (139,-21) {Next history \(H_{t+1}\)};

\path[box,draw=MethodRule,fill=MethodOrange!24] (122,-42) rectangle (156,-54);
\node[heading] at (139,-48) {Committed tokens};

% Actions on arrows.
\draw[flow,MethodAccentBlue] (30,-21)--(48,-21);
\node[act] at (39,-21) {Tick \(t\)};

\draw[flow,MethodLine,densely dashed] (15,-27)--(15,-42);
\node[act] at (15,-34.5) {Snapshot};

\draw[flow,MethodAccentBlue] (54,-27)--(54,-34.5)--(24,-34.5);
\node[act] at (39,-34.5) {Speak (\(t{=}\tau\))};

\draw[flow,MethodAccentOrange] (30,-48)--(48,-48);
\node[act] at (39,-48) {Init};

\draw[flow,MethodLine] (72,-27)--(72,-42);
\node[act] at (72,-34.5) {Continue};

\draw[flow,MethodAccentOrange,densely dashed] (94,-27)--(94,-42);
\node[act,text=MethodAccentOrange] at (94,-34.5) {Break};

\draw[flow,MethodAccentBlue] (104,-21)--(122,-21);

\draw[flow,MethodAccentOrange] (104,-48)--(122,-48);
\node[act] at (113,-48) {Commit};

\draw[flow,MethodLine] (139,-42)--(139,-27);
\node[act] at (139,-34.5) {Backfill};

% Top feedback loop back to live history for next tick t.
\draw[flow,MethodLine,rounded corners=1mm] (139,-15)--(139,-10)--(15,-10)--(15,-15);
\node[act] at (77,-10) {Backfill \& new inputs for next tick \(t\)};
\end{tikzpicture}
\caption{Dual-branch full-duplex reply generation mapped to Sections~\ref{sec:stream-decision}--\ref{sec:commit-history}. At the start of each tick \(t\), committed output from tick \(t-1\) and new inputs are backfilled into \(H_t\), after which the streaming decision branch (\ref{sec:stream-decision}) decides whether to start, continue, or break a reply. When a reply opens, the output branch (\ref{sec:continuous-output}) freezes \(H_\tau\) and extends \(y_{<j}\). On interruption or completion (\ref{sec:commit-history}), committed tokens and any break marker are merged back into \(H_{t+1}\) before the next tick's decision.}
\label{fig:architecture}
\end{figure}

\subsection{Streaming decision branch for interaction control}\label{sec:stream-decision}

The protocol runs on discrete decision \emph{ticks}. Each tick admits a new multimodal input window—comprising incoming user audio, sampled video frames when present, and any newly arrived tool results—alongside assistant tokens committed since the previous tick. At every tick \(t\), the \emph{streaming decision branch} evaluates this updated context and decides whether to start, continue, or interrupt a reply—for example, leaving an acknowledgment intact while issuing a \texttt{break} on a user correction. Silence and interruption are represented by two special control tokens (\texttt{silent} and \texttt{break}), while the content decision opens the output branch when the system is idle. Let \(H_t\) denote the main-branch conversation history at tick \(t\), which incorporates the audio, video, and text streams up to tick \(t\):
\begin{equation}
H_t = \bigl(H_{t-1},\; x_t^{\mathrm{audio}},\; x_t^{\mathrm{video}},\; x_t^{\mathrm{text}}\bigr), \qquad
d_t \sim p_\theta(\,\cdot \mid H_t),
\end{equation}
where \(x_t^{\mathrm{audio}}\) and \(x_t^{\mathrm{video}}\) are the incoming audio and video observations at tick \(t\), \(x_t^{\mathrm{text}}\) denotes the text inputs (committed reply tokens backfilled from tick \(t-1\) and any arrived tool messages), and \(d_t\) is the resulting decision.

\subsection{Output branch for continuous generation}\label{sec:continuous-output}

\begin{figure}[!t]
\centering
\begin{tikzpicture}[
  x=1mm,y=1mm,>=Stealth,text=MethodInk,font=\sffamily\footnotesize,
  row/.style={anchor=west,font=\sffamily\bfseries\footnotesize,inner sep=0pt},
  detail/.style={inner sep=0pt,font=\sffamily\footnotesize},
  event/.style={inner xsep=1.2mm,inner ysep=.6mm,rounded corners=.8mm,fill=white,draw=MethodRule,line width=.45pt},
  wave/.style={draw=MethodAccentBlue,line cap=round,line width=.62pt},
  commit/.style={fill=MethodOrange!82!MethodAccentOrange,draw=MethodOrange!70!MethodAccentOrange,rounded corners=.45mm,line width=.38pt}
]
% 7 uniform ticks from x=28 to x=154 (18mm per tick).
\path[fill=MethodBlue!17,draw=MethodRule,rounded corners=1.55mm,line width=.55pt] (0,0) rectangle (156,-47);
\draw[method arrow,MethodLine,line width=.58pt] (28,-6.8)--(154,-6.8);
\node[row,text=MethodLine] at (3,-6.8) {Time};
\foreach \x in {28,46,64,82,100,118,136,154}
  \draw[MethodLine!45,densely dashed,line width=.42pt] (\x,-11)--(\x,-44.5);
\foreach \k/\cx in {1/37,2/55,3/73,4/91,5/109,6/127,7/145}
  \node[event] at (\cx,-6.8) {Tick \k};

\node[row] at (3,-16.5) {Audio \& video};
\node[row] at (3,-24.5) {Main history};
\node[row] at (3,-32.5) {Decision};
\node[row] at (3,-40.5) {Output branch};
\foreach \y in {-16.5,-24.5,-32.5,-40.5}
  \draw[MethodRule,line width=.45pt] (28,\y)--(154,\y);

% Continuous video stream + user speech (Ticks 1-2), backchannel (Tick 4), correction (Ticks 5-6).
\path[fill=MethodBlue!45,rounded corners=.3mm] (28,-17.2) rectangle (154,-15.8);
\foreach \lo/\hi in {30/56,85/97,114/133}{
  \path[fill=MethodBlue,rounded corners=.55mm] (\lo,-18.7) rectangle (\hi,-14.3);
  \pgfmathsetmacro{\waveleft}{\lo+.65}
  \pgfmathsetmacro{\waveright}{\hi-.65}
  \draw[wave,domain=\waveleft:\waveright,samples=30,smooth,variable=\xx]
    plot ({\xx},{-16.5+.85*sin(108*(\xx-\lo))+.37*sin(259*(\xx-\lo))});
}
\node[detail,text=MethodAccentBlue,fill=MethodBlue!17,inner xsep=.6mm] at (43,-12.5) {Request};
\node[detail,text=MethodAccentBlue,fill=MethodBlue!17,inner xsep=.6mm] at (91,-12.5) {Backchannel};
\node[detail,text=MethodAccentBlue,fill=MethodBlue!17,inner xsep=.6mm] at (123.5,-12.5) {Correction};

% Main history: backfill at start of each tick; on break, merge remaining committed + break.
\foreach \x in {82.8,100.8,118.8}
  \path[commit] (\x,-26.15) rectangle ++(5.2,3.3);
\path[commit] (126.5,-26.15) rectangle ++(4.8,3.3);
\path[fill=MethodAccentOrange,rounded corners=.35mm] (132,-26.45) rectangle (134.2,-22.55);
\node[detail,text=MethodLine,fill=MethodBlue!17,inner xsep=.6mm] at (145,-24.5) {Updated};

% Every tick runs a decision after backfill.
\foreach \cx/\decision in {37/Silent,55/Silent,73/Content,91/Content,109/Content,145/Silent}{
  \node[detail,fill=MethodBlue!17,inner xsep=.8mm] at (\cx,-32.5) {\decision};
}
\node[detail,font=\sffamily\bfseries\footnotesize,text=MethodAccentOrange,fill=MethodBlue!17,inner xsep=.8mm] at (127,-32.5) {Break};

% Output branch lifecycle: Idle -> Open -> Continuous generation -> Closed on break -> Idle.
\node[detail,text=MethodLine,fill=MethodBlue!17,inner xsep=.6mm] at (46,-40.5) {Idle};
\path[fill=MethodOrange,rounded corners=.85mm] (64,-43) rectangle (127,-38);
\draw[MethodAccentOrange,line width=.85pt] (127,-43.3)--(127,-37.7);
\node[detail] at (95.5,-40.5) {Continuous generation};
\draw[MethodLine,densely dashed,rounded corners=.4mm,line width=.55pt] (128.2,-42.4) rectangle (135,-38.6);
\node[detail,text=MethodLine,fill=MethodBlue!17,inner xsep=.6mm] at (145,-40.5) {Closed};

% Legend.
\path[fill=white,draw=MethodRule,rounded corners=1.3mm,line width=.55pt] (0,-49) rectangle (156,-57.5);
\path[commit] (3,-55) rectangle ++(4.6,3.3);
\node[detail,anchor=west] at (9.5,-53.35) {\textbf{Committed} backfilled per tick};
\path[fill=MethodAccentOrange,rounded corners=.35mm] (66,-55.1) rectangle (68.2,-51.5);
\node[detail,anchor=west] at (70.5,-53.35) {\texttt{break} + \texttt{chunk\_eos}};
\draw[MethodLine,densely dashed,rounded corners=.4mm,line width=.6pt] (105,-55) rectangle ++(4.6,3.3);
\node[detail,anchor=west] at (111.5,-53.35) {\textbf{Uncommitted tail} discarded};
\end{tikzpicture}
\caption{Lifecycle of an output branch across discrete ticks. Every tick first backfills committed output into the main history and then runs a decision. After opening at Tick~3, the output branch generates continuously across Ticks~4--5 while each tick backfills prior committed tokens; a correction at Tick~6 triggers a \texttt{break}, merges remaining committed tokens with the break marker into the main history, discards the uncommitted tail, and closes the output branch.}
\label{fig:response-lifecycle}
\end{figure}
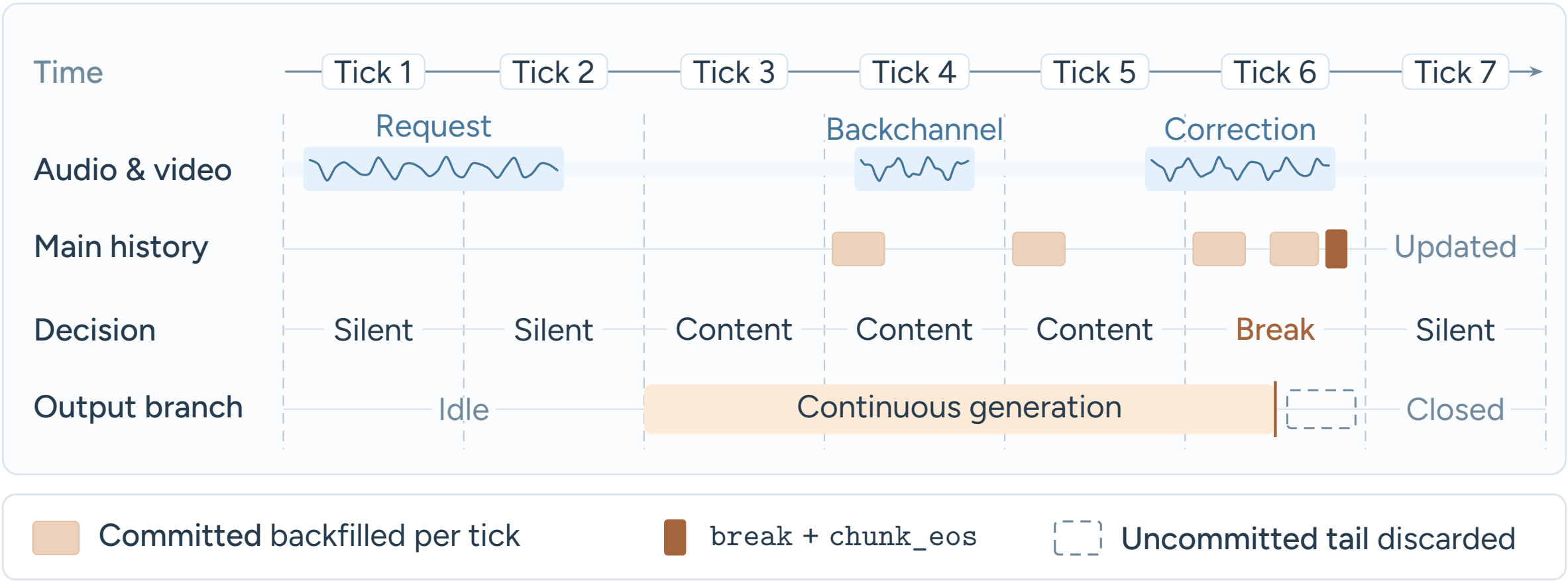

Existing streaming protocols interleave incoming multimodal observations and per-window control tokens directly with reply tokens in a single sequence~\citep{cui2026minicpm,orantqing2026gander,antgroup2026venus}, which interrupts continuous generation and shifts the next-token distribution when adapting a turn-based model. Rather than generating reply tokens inside the interleaved decision context, our protocol decouples continuous generation into a separate \emph{output branch}. The output branch opens on a frozen snapshot of the conversation when a decision initiates a reply at tick \(\tau\), and across subsequent ticks extends its own token prefix continuously until the reply completes or is interrupted. If a user correction triggers a \texttt{break}, a subsequent output branch can open from the updated main history that includes both the correction and all committed tokens merged back before the break, thereby maintaining contextual consistency across interruptions and subsequent response generation.

For an output branch opened at tick \(\tau\), each token is generated from the frozen snapshot \(H_\tau\) as
\begin{equation}
y_j \sim p_\theta(\,\cdot \mid H_\tau, y_{<j}),
\end{equation}
where \(y_j\) is the \(j\)-th generated token of that reply. Within an active reply, the decision tick \(t\) advances while the opening snapshot \(\tau\) stays fixed, and newly committed reply tokens are emitted for backfill at the start of the next tick. Figure~\ref{fig:architecture} shows these two update paths.

After a reply opens, the output branch conditions each new token on the onset snapshot and the reply prefix. New observations enter the decision branch and can trigger an interruption. At the same time, per-tick backfill keeps the streaming decision branch synchronized with committed output while allowing it to continue evaluating incoming inputs independently.

\subsection{Response state and history commitment}\label{sec:commit-history}

Because the streaming decision branch and the output branch operate in separate decoding contexts, the runtime must continuously coordinate their interaction and switch back and forth between them across ticks—opening, continuing, or closing the output branch while synchronizing committed output back into the main history. Each tick \(t\) executes in two phases: first backfilling committed outputs and new observations into the main decision history \(H_t\), and then running the tick-\(t\) decision \(d_t\). The meaning of \(d_t\) depends on the current output branch state. A \texttt{silent} decision leaves an idle system silent (retaining new inputs with no assistant frame) and allows an already active output branch to continue. A content decision signals speech when idle—triggering a snapshot and opening an output branch—and keeps the active output branch running when already open (e.g., across a user backchannel). A \texttt{break} closes the active output branch, discards its uncommitted tail, and returns the session to idle with the committed reply prefix preserved in the main history.

As shown in Figure~\ref{fig:response-lifecycle}, history commitment backfills outputs from the output branch into the main decision branch at every tick without sharing KV caches. During an active reply, tokens committed in tick \(t-1\) are serialized and backfilled into \(H_t\) before the tick-\(t\) decision runs. When a \texttt{break} occurs, any remaining committed tokens produced by the output branch up to that tick are merged back into the main decision history together with a \texttt{break} token, while the uncommitted draft tail is discarded and the output branch closes. Once an output branch closes, either upon natural completion (\texttt{EOS}) or on a \texttt{break}, all committed tokens have already been synchronized into the main decision history via text backfill. The runtime therefore tears down the closed branch immediately, releasing its frozen snapshot \(H_\tau\), decoding state, and standalone KV cache so that at most one active output branch exists at a time. Any subsequent reply branch then opens cleanly from the updated main history containing both the committed prefix and any user correction. In the documented audio runtime each tick receives input, setting the decision cadence, while audible interruption also depends on speech synthesis, queued audio, and client playback.

\begin{table}[H]
\centering
\caption{Actions, output-branch transitions, and main-history backfill in Figure~\ref{fig:response-lifecycle}.}
\label{tab:duplex-commit-contract}
\begingroup
\tangotablesetup
\renewcommand{\arraystretch}{1.06}
\begin{tabular*}{\linewidth}{@{\extracolsep{\fill}}llll@{}}
\toprule
\textbf{Interaction action} & \textbf{Decision} & \textbf{Output branch} & \textbf{Main history backfill}\\
\midrule
Idle pause (Ticks~1--2) & Silent & Idle & No assistant frame\\
Speak (Tick~3) & Content & Snapshot \& open & Text + \texttt{chunk\_eos}\\
Backchannel (Ticks~4--5) & Content & Continue active & Text + \texttt{chunk\_eos}\\
Correction (Tick~6) & Break & Discard tail \& close & Committed tokens + \texttt{break} + \texttt{chunk\_eos}\\
Natural completion & EOS & Emit ending \& close & Text + EOS\\
\bottomrule
\end{tabular*}
\endgroup
\end{table}

\begin{figure}[!t]
\centering
\begin{tikzpicture}[
  x=1mm,y=1mm,>=Stealth,text=MethodInk,font=\sffamily\footnotesize,
  row/.style={anchor=west,font=\sffamily\bfseries\footnotesize,inner sep=0pt},
  detail/.style={inner sep=0pt,font=\sffamily\footnotesize},
  event/.style={inner xsep=1.2mm,inner ysep=.6mm,rounded corners=.8mm,fill=white,draw=MethodRule,line width=.45pt},
  wave/.style={draw=MethodAccentBlue,line cap=round,line width=.62pt},
  commit/.style={fill=MethodOrange!82!MethodAccentOrange,draw=MethodOrange!70!MethodAccentOrange,rounded corners=.45mm,line width=.38pt}
]
% 7 uniform ticks from x=28 to x=154 (18mm per tick).
\path[fill=MethodBlue!17,draw=MethodRule,rounded corners=1.55mm,line width=.55pt] (0,12) rectangle (156,-47);
\draw[method arrow,MethodLine,line width=.58pt] (28,5.2)--(154,5.2);
\node[row,text=MethodLine] at (3,5.2) {Time};
\foreach \x in {28,46,64,82,100,118,136,154}
  \draw[MethodLine!45,densely dashed,line width=.42pt] (\x,1)--(\x,-44.5);
\foreach \k/\cx in {1/37,2/55,3/73,4/91,5/109,6/127,7/145}
  \node[event] at (\cx,5.2) {Tick \k};

\node[row] at (3,-4.5) {Audio};
\node[row] at (3,-15.5) {Video};
\node[row] at (3,-24.5) {Main history};
\node[row] at (3,-32.5) {Decision};
\node[row] at (3,-40.5) {Output branch};
\foreach \y in {-4.5,-24.5,-32.5,-40.5}
  \draw[MethodRule,line width=.45pt] (28,\y)--(154,\y);

\draw[wave,domain=28:154,samples=300,smooth,variable=\xx]
  plot ({\xx},{-4.5+.42*sin(94*\xx)+.25*sin(101*\xx)});

\foreach \cx/\frameid in {37/hole,55/t1,73/t2,91/t3,109/t4,127/t5,145/t6}{
  \node[inner sep=0pt] at (\cx,-15.5)
    {\includegraphics[width=15mm,height=9mm,keepaspectratio]{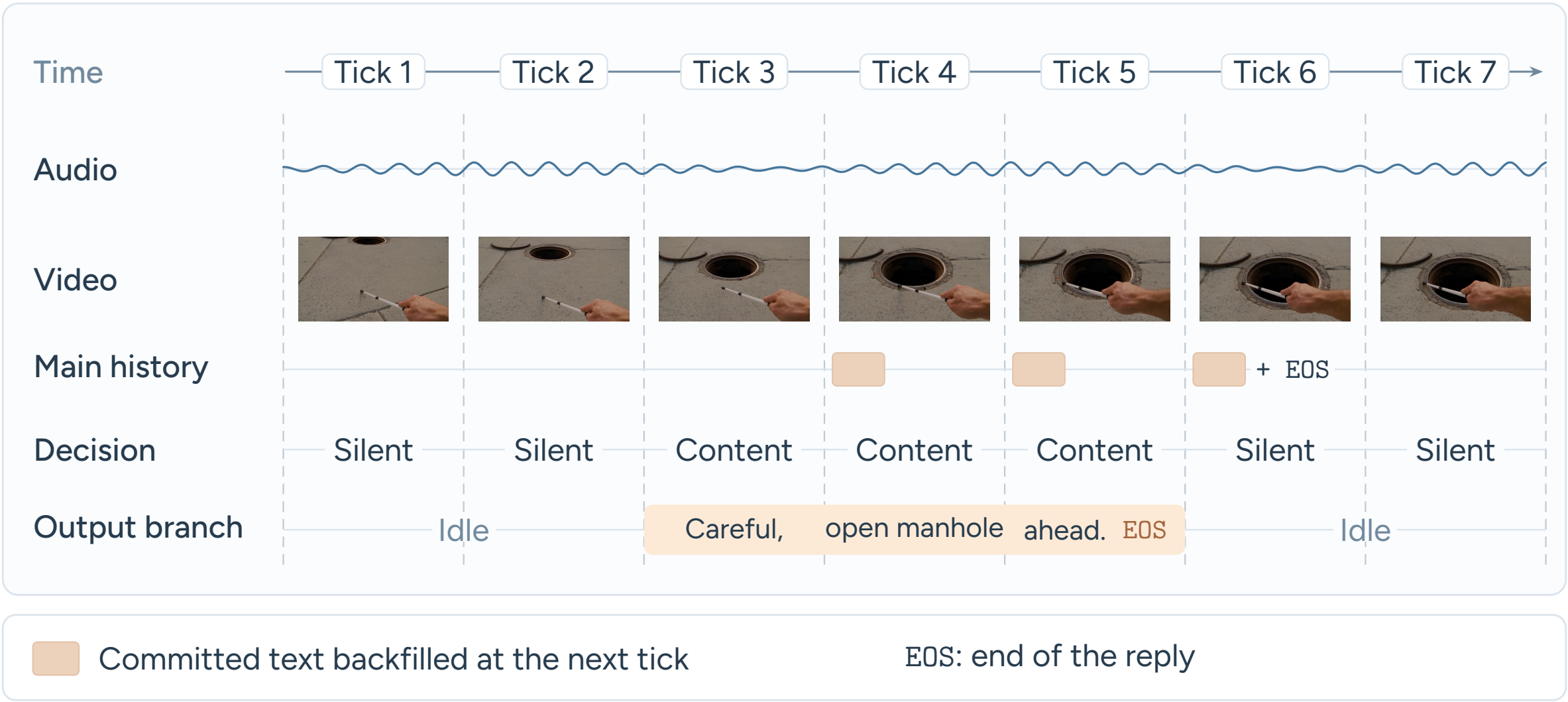}};
}

% Committed fragments enter history at the start of the following tick.
\foreach \x in {82.8,100.8,118.8}
  \path[commit] (\x,-26.15) rectangle ++(5.2,3.3);
\node[detail,anchor=west,font=\ttfamily\scriptsize,fill=MethodBlue!17,inner xsep=.5mm] at (124.5,-24.5) {+ EOS};

\foreach \cx/\decision in {37/Silent,55/Silent,73/Content,91/Content,109/Content,127/Silent,145/Silent}
  \node[detail,fill=MethodBlue!17,inner xsep=.8mm] at (\cx,-32.5) {\decision};

\path[fill=MethodOrange,rounded corners=.85mm] (64,-43) rectangle (118,-38);
\foreach \cx/\words in {73/{Careful,},91/{open manhole},106/{ahead.}}
  \node[detail,font=\sffamily\scriptsize] at (\cx,-40.5) {\words};
\node[detail,font=\ttfamily\scriptsize,text=MethodAccentOrange] at (114,-40.5) {EOS};
\foreach \cx in {46,136}
  \node[detail,text=MethodLine,fill=MethodBlue!17,inner xsep=.6mm] at (\cx,-40.5) {Idle};

\path[fill=white,draw=MethodRule,rounded corners=1.3mm,line width=.55pt] (0,-49) rectangle (156,-57.5);
\path[commit] (3,-55) rectangle ++(4.6,3.3);
\node[detail,anchor=west] at (9.5,-53.35) {Committed text backfilled at the next tick};
\node[detail,anchor=west] at (90,-53.35) {\texttt{EOS}: end of the reply};
\end{tikzpicture}
\caption{Pedestrian assistance near an open manhole. The frames show the pedestrian approaching the manhole. In the illustrated interaction, the decision is \texttt{Silent} at Ticks~1--2. At Tick~3, the assistant recognizes the open manhole and starts a warning. The output branch finishes the warning with \texttt{EOS} at Tick~5. Tick~6 backfills the final words and \texttt{EOS} into the main history, and the decision is \texttt{Silent} at Ticks~6--7. The audio trace is schematic.}
\label{fig:pedestrian-assistance}
\end{figure}

Table~\ref{tab:duplex-commit-contract} summarizes each interaction action, its output-branch transition, and the corresponding main-history backfill. Specifically, during an \emph{idle pause} (Ticks~1--2), a \texttt{Silent} decision keeps the output branch idle and appends no assistant frame to the main history. When the assistant initiates a reply (\emph{speak}, Tick~3), a \texttt{Content} decision snapshots the current history and opens an output branch, backfilling committed text terminated by \texttt{chunk\_eos}. Across a brief user \emph{backchannel} (Ticks~4--5), the decision remains \texttt{Content} so the active output branch continues uninterrupted while per-tick fragments are backfilled with \texttt{chunk\_eos}. On a user \emph{correction} (Tick~6), a \texttt{Break} decision discards the uncommitted tail, closes the output branch, and merges the remaining committed tokens together with \texttt{break} and \texttt{chunk\_eos} into the main history. Finally, in \emph{natural completion}, the output branch emits the ending and closes, writing the final text and \texttt{EOS} to the main history, as illustrated on a live pedestrian-assistance video stream in Figure~\ref{fig:pedestrian-assistance}, where a proactive warning about an open manhole finishes cleanly with \texttt{EOS} while the video continues. Here, \texttt{chunk\_eos} only delimits serialized intermediate fragments for the decision branch while the output branch continues generating across these boundaries; the full ending consists of the message end followed by the sampling EOS and must come from the output branch, so an end marker in a decision span cannot by itself complete the reply.

\subsection{Optional transcript visibility and semantic turns}\label{sec:transcript-visibility}

While raw audio carries prosody, timing, and low-latency interruption cues, a backbone adapted from turn-based interaction often reasons more reliably over explicit text—particularly for named entities, numbers, domain terms, noisy speech, and multi-turn recall or downstream tool delegation. To combine these strengths without slowing real-time control, the runtime supports an optional extension that admits streaming automatic speech recognition (ASR) transcripts as supporting evidence while keeping raw audio primary.

ASR transcripts are injected only when the decision branch decides to speak. Specifically, when a \texttt{Content} decision opens a new output branch at tick \(\tau\), the accepted transcript prefix \(A_\tau\) for the current turn is placed immediately before the assistant header so the output branch decodes \(y_j \sim p_\theta(\,\cdot \mid H_\tau, A_\tau, y_{<j})\), and this transcript is then retained in the main history context (sitting after its turn's audio and before the corresponding committed reply) for subsequent ticks. A transcript revision alone never alters an already active output branch: if a user correction arrives mid-reply, its audio immediately informs the next streaming decision, and the revised transcript is adopted and retained in context only if the decision issues a \texttt{break} and a subsequent speak decision opens a fresh output branch. This gives each new reply access to the transcript available at its onset while preserving a stable decoding context throughout response generation.

\subsection{Asynchronous delegation and result delivery}\label{sec:duplex-tool-return}

\begin{figure}[!t]
\centering
\begin{tikzpicture}[
  x=1mm,y=1mm,>=Stealth,text=MethodInk,font=\sffamily\footnotesize,
  row/.style={anchor=west,font=\sffamily\bfseries\footnotesize,inner sep=0pt},
  detail/.style={inner sep=0pt,font=\sffamily\footnotesize},
  event/.style={inner xsep=1.2mm,inner ysep=.6mm,rounded corners=.8mm,fill=white,draw=MethodRule,line width=.45pt},
  wave/.style={draw=MethodAccentBlue,line cap=round,line width=.62pt},
  commit/.style={fill=MethodOrange!82!MethodAccentOrange,draw=MethodOrange!70!MethodAccentOrange,rounded corners=.45mm,line width=.38pt}
]
% 7 uniform ticks x=28..154, 18mm each; 5 uniform rows (8mm spacing).
\path[fill=MethodBlue!17,draw=MethodRule,rounded corners=1.55mm,line width=.55pt] (0,0) rectangle (156,-54.5);
% Time axis.
\draw[method arrow,MethodLine,line width=.58pt] (28,-6.8)--(154,-6.8);
\node[row,text=MethodLine] at (3,-6.8) {Time};
% Tick dividers.
\foreach \x in {28,46,64,82,100,118,136,154}
  \draw[MethodLine!45,densely dashed,line width=.42pt] (\x,-11)--(\x,-52.5);
% Tick labels.
\foreach \k/\cx in {1/37,2/55,3/73,4/91,5/109,6/127,7/145}
  \node[event] at (\cx,-6.8) {Tick \k};

% Row baselines.
\foreach \y/\lbl in {-16.5/{Audio \& video},-24.5/{Main history},-32.5/{Decision},-40.5/{Output branch},-48.5/{Tool runtime}}{
  \node[row] at (3,\y) {\lbl};
  \draw[MethodRule,line width=.45pt] (28,\y)--(154,\y);
}

%% Row 1 – Audio & video.
\path[fill=MethodBlue!45,rounded corners=.3mm] (28,-17.2) rectangle (154,-15.8);
\foreach \lo/\hi in {30/45,85/97}{
  \path[fill=MethodBlue,rounded corners=.55mm] (\lo,-18.7) rectangle (\hi,-14.3);
  \pgfmathsetmacro{\waveleft}{\lo+.65}
  \pgfmathsetmacro{\waveright}{\hi-.65}
  \draw[wave,domain=\waveleft:\waveright,samples=30,smooth,variable=\xx]
    plot ({\xx},{-16.5+.85*sin(108*(\xx-\lo))+.37*sin(259*(\xx-\lo))});
}
\node[detail,text=MethodAccentBlue,fill=MethodBlue!17,inner xsep=.6mm] at (37.5,-12.5) {Request};
\node[detail,text=MethodAccentBlue,fill=MethodBlue!17,inner xsep=.6mm] at (91,-12.5) {Follow-up};

%% Row 2 – Main history: committed backfill at Tick 3, tool result before Tick 7.
\path[commit] (64.8,-26.15) rectangle ++(5.2,3.3);
\node[detail,font=\sffamily\scriptsize,fill=MethodBlue!85,draw=MethodAccentBlue!65,rounded corners=.45mm,inner xsep=1mm,inner ysep=.65mm,line width=.38pt] at (145,-24.5) {Tool result};

%% Row 3 – Decision: Delegate replaces Silent at Ticks 3 and 4.
\foreach \cx/\lbl in {37/Silent,55/Content,109/Silent,127/Silent,145/Content}{
  \node[detail,fill=MethodBlue!17,inner xsep=.8mm] at (\cx,-32.5) {\lbl};
}
\foreach \cx in {73,91}{
  \node[detail,font=\sffamily\bfseries\footnotesize,text=MethodAccentBlue,fill=MethodBlue!17,inner xsep=.8mm] at (\cx,-32.5) {Delegate};
}

%% Row 4 – Output branch: active directly under Content decisions (Ticks 2 and 7).
\node[detail,text=MethodLine,fill=MethodBlue!17,inner xsep=.6mm] at (37,-40.5) {Idle};
\path[fill=MethodOrange,rounded corners=.85mm] (46,-43) rectangle (64,-38);
\node[detail] at (55,-40.5) {Checking\ldots};
\node[detail,text=MethodLine,fill=MethodBlue!17,inner xsep=.6mm] at (118,-40.5) {Idle};
\path[fill=MethodOrange,rounded corners=.85mm] (136,-43) rectangle (154,-38);
\node[detail] at (145,-40.5) {Answer};

%% Row 5 – Tool runtime (unified MethodBlue palette matching Figs. 3--4).
\path[fill=MethodBlue!85,draw=MethodAccentBlue!70,rounded corners=.85mm,line width=.45pt] (64,-51) rectangle (136,-46);
\node[detail,text=MethodInk] at (100,-48.5) {Background model running};
% Dispatch arrows from Delegate decisions to Tool runtime.
\foreach \x in {73,91}
  \draw[method arrow,MethodAccentBlue,densely dashed] (\x,-34.8)--(\x,-46);
% Result delivery arrow from Tool runtime up to Main history before Tick 7.
\draw[method arrow,MethodAccentBlue] (136,-46)--(136,-24.5)--(137.8,-24.5);

% Legend.
\path[fill=white,draw=MethodRule,rounded corners=1.3mm,line width=.55pt] (0,-56.5) rectangle (156,-65);
\path[commit] (3,-62.5) rectangle ++(4.6,3.3);
\node[detail,anchor=west] at (9.5,-60.85) {\textbf{Committed} backfilled per tick};
\path[fill=MethodOrange,rounded corners=.6mm] (66,-62.6) rectangle (76,-59);
\node[detail,anchor=west] at (77.5,-60.85) {Output branch active};
\path[fill=MethodBlue!85,draw=MethodAccentBlue!70,rounded corners=.6mm,line width=.45pt] (111,-62.6) rectangle (121,-59);
\node[detail,anchor=west] at (122.5,-60.85) {Tool running};
\end{tikzpicture}
\caption{Asynchronous delegation across 7 ticks. At tick~2, a \texttt{Content} decision opens the output branch to acknowledge the request. At ticks~3 and~4, the decision branch issues \texttt{Delegate} calls for the initial meeting lookup and the user's follow-up refinement (Pacific Time and room). The background model delivers the combined tool result into the main history before tick~7, where a \texttt{Content} decision opens the output branch to deliver the answer.}
\label{fig:tool-timeline}
\end{figure}
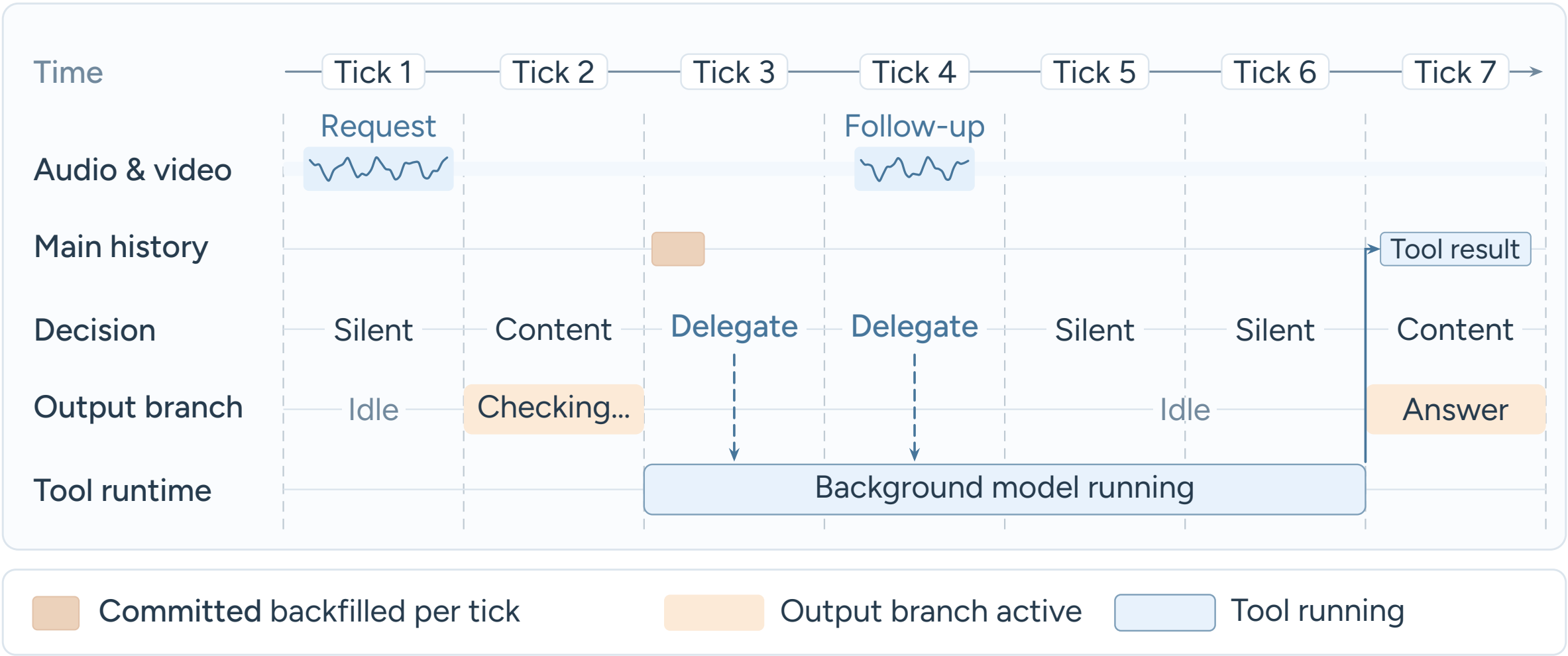

The protocol supports asynchronous collaboration between a \emph{foreground model} and a \emph{background model with harness} so that tool use, external lookups, and complex reasoning do not stall real-time interaction (Figure~\ref{fig:tool-timeline}). The foreground model remains dedicated to low-latency full-duplex conversation over live audio and video streams, while the background model executes long-running tasks and tool calls in parallel and delivers results back to the foreground once ready.

\begin{tcolorbox}[
  enhanced,colback=TodayMist!55,colframe=TodayRule,boxrule=0.5pt,arc=1.5mm,
  left=4mm,right=4mm,top=2.5mm,bottom=2.5mm,
  before skip=6pt,after skip=9pt
]
\sffamily\footnotesize
\renewcommand{\arraystretch}{1.22}
\begin{tabular}{@{}l@{\hspace{4mm}}>{\raggedright\arraybackslash}p{\dimexpr\linewidth-26mm\relax}@{}}
\textbf{Interface} & \texttt{delegate(\{"query": "<task description>"\})} \\
\textbf{Initial call} & \texttt{delegate(\{"query": "Find the start time of the May 12 design review."\})} \\
\textbf{Follow-up} & \texttt{delegate(\{"query": "Convert it to Pacific Time and include the meeting room."\})} \\
\textbf{Tool return} & \texttt{\{"role": "tool", "content": "Design review: 10:00 AM PST on May 12, Room 4B."\}}
\end{tabular}
\end{tcolorbox}

We write \texttt{delegate(query)} for a foreground request to the background executor, where the task description specifies concrete parameters such as an explicit date rather than leaving them implicit. Because subsequent \texttt{delegate} calls share the same persistent background context, the foreground model can directly refine or extend a delegated task while it is still running without restating the original request. In the example above and in Figure~\ref{fig:tool-timeline}, the initial call asks for the start time of the May~12 design review; when the user adds follow-up constraints mid-flight, the foreground model issues a second \texttt{delegate} call to convert the time to Pacific Time and include the meeting room. Both calls enter the same background context, so the follow-up resolves directly against the active lookup and the background model returns the combined result (\texttt{10:00 AM PST on May 12, Room 4B}) as a single tool message. When the result arrives, the tool message enters the main conversation history before the next decision (closing any active output branch in the transcript-enabled runtime).

Through delegation requests and returned tool messages, the foreground and background remain loosely coupled, allowing the background side to plug into different agent harnesses depending on the task—ranging from lightweight API and personal-tool executors to web-search agents, code-execution sandboxes, or multi-step reasoning workflows. This modularity enables the assistant to handle diverse downstream tasks without retraining or modifying the foreground full-duplex model.

\section{Data Construction and Training}\label{sec:training}

\begin{figure}[!t]
\centering
\begin{tikzpicture}[
  x=1mm,y=1mm,>=Stealth,font=\sffamily\footnotesize,text=MethodInk,
  stagecap/.style={anchor=west,font=\sffamily\bfseries\footnotesize,text=MethodLine,inner sep=0pt},
  heading/.style={anchor=center,font=\sffamily\bfseries\footnotesize,inner sep=0pt},
  sub/.style={anchor=center,font=\sffamily\scriptsize,text=MethodLine,inner sep=0pt},
  act/.style={font=\sffamily\scriptsize,fill=white,inner xsep=1mm,inner ysep=.35mm},
  pill/.style={font=\sffamily\scriptsize,fill=white,draw=MethodRule,rounded corners=1mm,inner xsep=2mm,inner ysep=.6mm,line width=.45pt},
  box/.style={rounded corners=1.35mm,line width=.5pt}
]
% Top half: symmetric 3-column layout about x=78mm.
% Left 0..32 (32mm) | Center 39..117 (78mm) | Right 124..156 (32mm), gaps 7mm each.
\node[stagecap] at (0,-2) {01\enspace Materials};
\node[stagecap] at (39,-2) {02\enspace Multi-turn simulation};
\node[stagecap] at (124,-2) {03\enspace Review \& refine};
\draw[MethodRule,line width=.6pt] (0,-5.2)--(32,-5.2) (39,-5.2)--(117,-5.2) (124,-5.2)--(156,-5.2);

% Stage 01: single unified input-sources card (32x40mm, y=-9..-49), aligned with Stage 03.
\path[box,draw=MethodRule,fill=MethodBlue!26] (0,-9) rectangle (32,-49);
\node[heading] at (16,-13.8) {Input sources};
\draw[MethodRule,line width=.5pt] (4,-17.2)--(28,-17.2);
\node[sub,text=MethodInk] at (16,-23.8) {\textbf{Text sources}};
\node[sub,text=MethodLine] at (16,-28.4) {Topics · docs · scripts};
\draw[MethodRule,line width=.45pt] (6,-33.2)--(26,-33.2);
\node[sub,text=MethodInk] at (16,-38.6) {\textbf{Real media}};
\node[sub,text=MethodLine] at (16,-43.2) {Real audio · real AV};

% Stage 02: 2x2 uniform grid inside center frame (y=-9..-49).
% Top row: User -> Assistant (straight horizontal flow); Bottom row: Action sampler, Delegate simulator.
\path[box,draw=MethodRule,fill=MethodBlue!14] (39,-9) rectangle (117,-49);

\path[box,draw=MethodAccentBlue,fill=MethodBlue] (42,-11.5) rectangle (75,-24.5);
\node[heading] at (58.5,-16) {User simulator};
\node[sub] at (58.5,-20.8) {Utterance \& context};

\path[box,draw=MethodAccentBlue,fill=MethodBlue] (81,-11.5) rectangle (114,-24.5);
\node[heading] at (97.5,-16) {Assistant simulator};
\node[sub] at (97.5,-20.8) {Reply · decision · call};

\path[box,draw=MethodRule,fill=white] (42,-33.5) rectangle (75,-46.5);
\node[heading] at (58.5,-38) {Action sampler};
\node[sub] at (58.5,-42.8) {Normal · break · update};

\path[box,draw=MethodAccentOrange,fill=MethodOrange] (81,-33.5) rectangle (114,-46.5);
\node[heading] at (97.5,-38) {Delegate simulator};
\node[sub] at (97.5,-42.8) {Async task \& timing};

% Stage 03: single unified review card mirroring Stage 01 (32x40mm, y=-9..-49).
\path[box,draw=MethodAccentOrange,fill=MethodOrange!36] (124,-9) rectangle (156,-49);
\node[heading] at (140,-13.8) {Review \& refine};
\draw[MethodAccentOrange!40,line width=.45pt] (128,-17.2)--(152,-17.2);
\node[sub,text=MethodInk] at (140,-21.8) {Factual grounding};
\node[sub,text=MethodInk] at (140,-27) {Context coherence};
\node[sub,text=MethodInk] at (140,-32.2) {Action \& timing};
\node[sub,text=MethodInk] at (140,-37.4) {Delegation validity};
\draw[MethodAccentOrange!40,line width=.45pt] (128,-41.2)--(152,-41.2);
\node[sub,font=\sffamily\bfseries\scriptsize,text=MethodAccentOrange] at (140,-45.1) {Valid history only};

% Clean, zero-crossing flows.
% Stage-to-stage arrows between 01 -> 02 -> 03 (centered at y=-29, outside module frames).
\draw[-{Stealth[length=2.2mm,width=1.9mm]},MethodLine,line width=1.05pt,line cap=round] (32.8,-29)--(38.2,-29);
\draw[-{Stealth[length=2.2mm,width=1.9mm]},MethodLine,line width=1.05pt,line cap=round] (117.8,-29)--(123.2,-29);

% Internal flows inside Stage 02.
\draw[method arrow,MethodAccentBlue] (75,-18)--(81,-18);

% Action sampler -> both User simulator and Assistant simulator (forking at y=-29).
\draw[method arrow,MethodLine] (58.5,-33.5)--(58.5,-24.5);
\draw[method arrow,MethodLine] (58.5,-29)--(89,-29)--(89,-24.5);

% Delegate dispatch and async result (vertical pair between Assistant and Delegate).
\draw[method arrow,MethodAccentOrange] (99,-24.5)--(99,-33.5);
\draw[method arrow,MethodAccentOrange,densely dashed] (106,-33.5)--(106,-24.5);

% History feedback loop from Stage 03 back to Stage 01 (symmetric about x=78mm).
\draw[method arrow,MethodAccentBlue,densely dashed,rounded corners=1mm] (140,-49)--(140,-55.5)--(16,-55.5)--(16,-49);
\node[act,text=MethodAccentBlue] at (78,-55.5) {Commit valid history \(\to\) next turn};

% Centered stage transition down to Stage 04.
\draw[method arrow,MethodLine,line width=.7pt] (78,-58)--(78,-68.5);
\node[pill,text=MethodInk] at (78,-63) {After \(N\) turns};

% Stage 04: symmetric fork-join layout (Left 0..42 | Center 50..106 | Right 114..156, gaps 8mm).
\node[stagecap] at (0,-71.5) {04\enspace Post-conversation rendering \& alignment};
\draw[MethodRule,line width=.6pt] (0,-74.5)--(156,-74.5);

\path[box,draw=MethodRule,fill=white] (0,-77) rectangle (42,-103);
\node[heading] at (21,-87.2) {Complete script};
\node[sub] at (21,-92.8) {Dialogue · actions};

\path[box,draw=MethodAccentBlue,fill=MethodBlue!60] (50,-77) rectangle (106,-88.5);
\node[heading] at (78,-80.6) {Speech synthesis (TTS)};
\node[sub] at (78,-85.2) {Script-to-speech · acoustic augment};

\path[box,draw=MethodAccentOrange,fill=MethodOrange!55] (50,-91.5) rectangle (106,-103);
\node[heading] at (78,-95.1) {Video synthesis \& sync};
\node[sub] at (78,-99.7) {Script-to-video · real AV sync};

\path[box,draw=MethodAccentBlue,line width=.75pt,fill=MethodBlue!24] (114,-77) rectangle (156,-103);
\node[heading] at (135,-87.2) {Training trajectories};
\node[sub] at (135,-92.8) {Decision / Output};

% Symmetric fork (42..50) and join (106..114) arrows.
\draw[MethodLine,line width=.68pt] (42,-90)--(46,-90);
\draw[method arrow,MethodAccentBlue] (46,-90)--(46,-82.75)--(50,-82.75);
\draw[method arrow,MethodAccentOrange] (46,-90)--(46,-97.25)--(50,-97.25);

\draw[MethodAccentBlue,line width=.68pt] (106,-82.75)--(110,-82.75)--(110,-90);
\draw[MethodAccentOrange,line width=.68pt] (106,-97.25)--(110,-97.25)--(110,-90);
\draw[method arrow,MethodLine] (110,-90)--(114,-90);
\end{tikzpicture}
\caption{Unified dual-simulator pipeline for multi-turn interaction data construction. Top: both text sources and real audio/audiovisual inputs feed the multi-turn simulation loop, where the action sampler and asynchronous delegate simulator drive the assistant simulator through turn-level review before committing valid history. Bottom: once a multi-turn script completes, speech synthesis (TTS) and video synthesis/synchronization render and align the audiovisual streams to produce Decision and Output training trajectories.}
\label{fig:data-pipeline}
\end{figure}
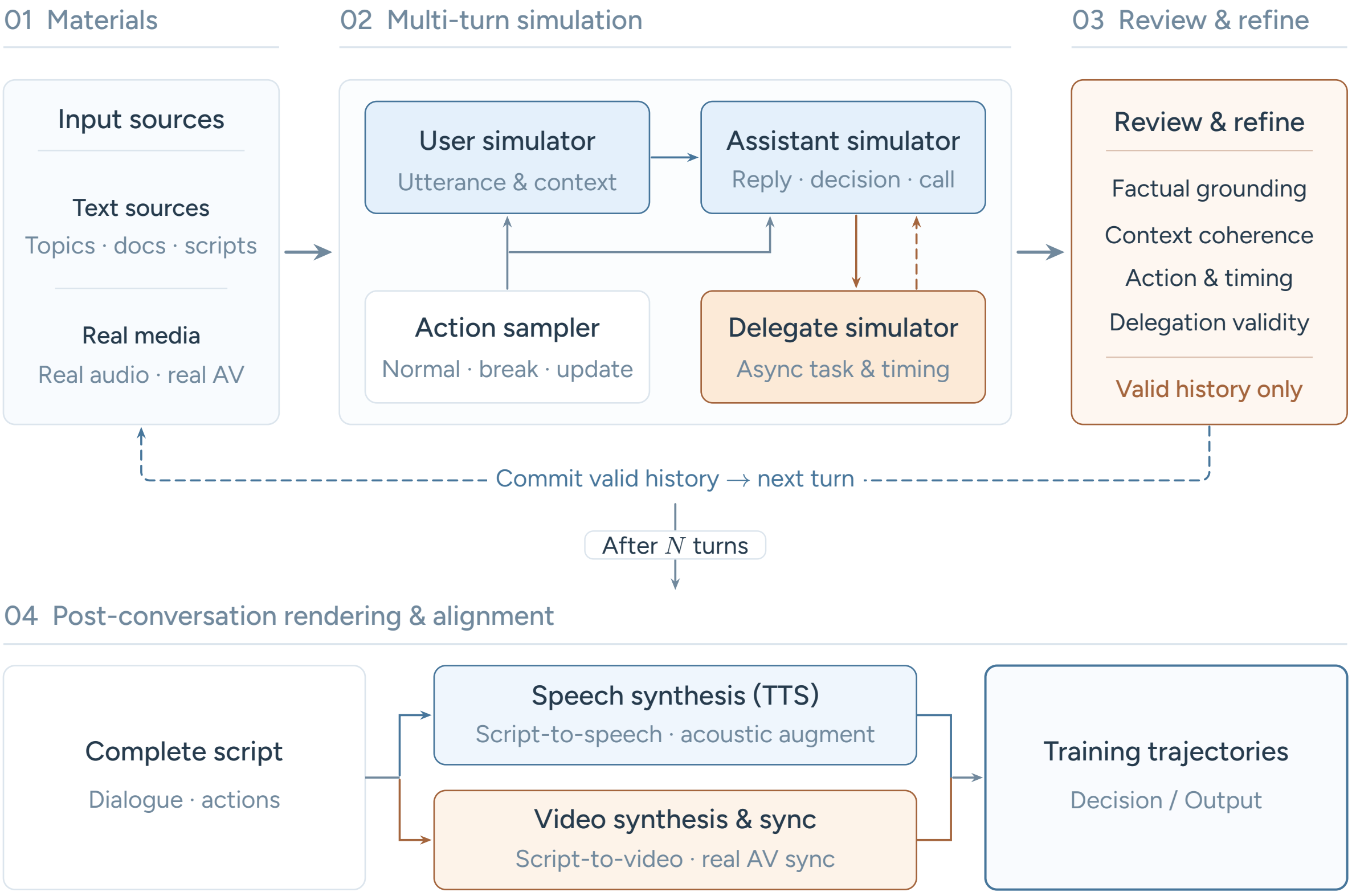

Training a model for the dual-branch protocol in Section~\ref{sec:overview} requires data that goes beyond clean, turn-based question--answer pairs. Real full-duplex interaction involves backchannels, pauses, mid-sentence interruptions, corrections, and asynchronous tool updates, all governed by strict temporal causality: the assistant must never rely on future video frames, unspoken user continuations, or uncommitted draft tails. At the same time, learning streaming interaction control should not erode general multimodal understanding or distort the underlying turn-based output distribution.

To meet these requirements, Section~\ref{sec:data-construction} presents a four-stage dual-simulator data pipeline (Figure~\ref{fig:data-pipeline}) that combines text sources with real audio and audiovisual media, simulates multi-turn exchanges with sampled actions and asynchronous delegation, verifies each turn through content and timing review before committing valid history, and renders synchronized speech and video streams into aligned Decision and Output trajectories. Section~\ref{sec:training-recipe} then describes our dual-branch training strategy and how supervision differs between the streaming decision branch and the output branch.

\subsection{Multi-turn interaction data construction}\label{sec:data-construction}

\noindent\textbf{Materials and input sources.} For a streaming assistant, a scenario must specify when the participants can see or hear the evidence behind each turn. We construct multi-turn interaction trajectories through a four-stage dual-simulator pipeline with turn-level review and post-conversation media rendering (Figure~\ref{fig:data-pipeline}). The pipeline accommodates two complementary input sources within the same simulation loop: \emph{text sources} (public topics, knowledge passages, historical dialogues, and transcripts) that drive script-to-media synthetic dialogues, and \emph{real media} (real audio and audiovisual recordings) that ground simulated exchanges in authentic acoustics and visual scenes. In audiovisual scenarios, source videos expose only the visible frames up to the current timestamp, ensuring visual grounding without leaking future frames or review annotations to the assistant; auxiliary text materials are likewise restricted to prompt construction and verification rather than extra assistant context.

\noindent\textbf{Multi-turn simulation and asynchronous delegation.} Within the multi-turn simulation loop, a turn-level action sampler proposes natural interaction behaviors conditioned on the dialogue history—spanning ordinary exchanges, backchannels, interruptions, pauses, corrections, topic shifts, and condition updates—without forcing artificial action changes on every turn. Given the valid history, topic materials, and sampled action (plus the current visual frame in video scenarios), the user simulator produces natural user utterances and action labels in text. The assistant simulator observes only the current user utterance, the committed history, and any causally visible video prefix, and outputs a candidate reply, interaction decisions, and optional \texttt{delegate(query)} calls; it never sees future user continuations or previously uncommitted draft tails. Whenever delegation is triggered, a background delegate simulator emulates asynchronous execution, return timing, and task outcomes (success, failure, or cancellation), allowing the foreground dialogue to continue while waiting and updating behavior when the user modifies or cancels constraints mid-task.

\noindent\textbf{Review, refinement, and valid-history commitment.} Every simulated turn passes through a review-and-refine gate that checks factual grounding, contextual coherence, interaction plausibility, and delegation validity—including arguments, cancellation handling, and return timing (forbidding the assistant from claiming completion before the result arrives). Failing turns undergo at most one revision and re-verification; if a turn still fails, its supervision is disabled via a zero loss mask (\(\text{mask}=0\)) rather than silently corrupting training targets. Crucially, only the final reviewed output is committed into the history passed to subsequent turns, and any uncommitted draft tail truncated by an interruption is excluded from the valid history, matching the history-commitment contract in Section~\ref{sec:commit-history}.

\noindent\textbf{Post-conversation rendering and trajectory alignment.} Once a dialogue reaches the target number of turns, the finalized script—recording utterances, actions, speaker profiles, loss masks, and delegation events—enters post-conversation rendering through two coupled media synthesis paths. On the audio side, \emph{speech synthesis} renders user turns (and assistant turns where required) via text-to-speech, controlling speaking rate and pauses, segmenting long utterances to preserve voice consistency, and applying acoustic augmentation (such as ambient noise, reverberation, and overlapped speech) while retaining real recordings where appropriate. On the visual side, \emph{video synthesis and synchronization} complements real footage with synthetic visual streams that place screen updates, object state changes, or event triggers at controlled timestamps, enabling scalable construction of proactive audiovisual interventions and visually grounded corrections. Because synthesized speech durations can shift exact event boundaries relative to the script, a final verification pass re-checks pause, interruption, and visual-evidence arrival timestamps against measured audio durations on the discrete tick grid, validating causal prefixes before emitting aligned training targets and loss masks for both the streaming decision branch and the output branch.

\subsection{Dual-branch training strategy}\label{sec:training-recipe}

Full-duplex interaction places two competing demands on the model: it must make frequent, low-latency control decisions over interleaved streaming observations, while still generating coherent, multi-sentence replies without degrading the output distribution of the underlying turn-based backbone. Training solely on a single interleaved sequence exposes reply generation to constant observation insertions and control markers, whereas separating the two roles into disjoint models prevents them from sharing a unified representation of the conversation and visual scene. We therefore adopt a \emph{joint dual-branch training strategy} under shared parameters \(p_\theta\), directly aligning training with the two decoding paths used at inference time.

Although both branches are trained on the aligned multi-turn trajectories from Section~\ref{sec:data-construction}, they differ in both context construction and supervision objectives. \textbf{On the streaming decision branch}, supervision is applied at every tick over the interleaved main history \(H_t\) (combining incoming audio/video, backfilled committed fragments, and arrived tool messages), targeting interaction control boundaries: \texttt{silent}, \texttt{break}, content decisions that initiate speech, and decisions to invoke a tool. Because \texttt{silent} ticks dominate listening intervals, we assign a higher weight \(w_t\) at speech onset and key state transitions to mitigate class imbalance, without redundantly supervising full reply continuations inside the decision stream. \textbf{On the output branch}, standard autoregressive language modeling loss is applied continuously over the frozen onset snapshot \(H_\tau\) (or \((H_\tau, A_\tau)\) when optional transcripts are enabled) without interleaved observations or control tokens, supervising complete responses up to natural completion while honoring turn-level loss masks.

Formally, the joint training objective combines the two branch losses under the shared parameters \(\theta\):
\begin{equation}
\mathcal{L}(\theta) = \mathcal{L}_{\mathrm{dec}}(\theta) + \lambda\,\mathcal{L}_{\mathrm{out}}(\theta),
\end{equation}
where \(\mathcal{L}_{\mathrm{dec}}\) is the per-tick decision loss over \(H_t\) (with upweighted speech-onset and transition ticks), \(\mathcal{L}_{\mathrm{out}}\) is the standard autoregressive output loss over the frozen snapshot \(H_\tau\), and \(\lambda > 0\) balances interaction control against continuous generation. General multimodal understanding examples contribute only to \(\mathcal{L}_{\mathrm{out}}\), so their targets supervise reply generation directly.

\section{Evaluation}\label{sec:evaluation}

\begin{figure}
    \centering
    \includegraphics[width=1\linewidth]{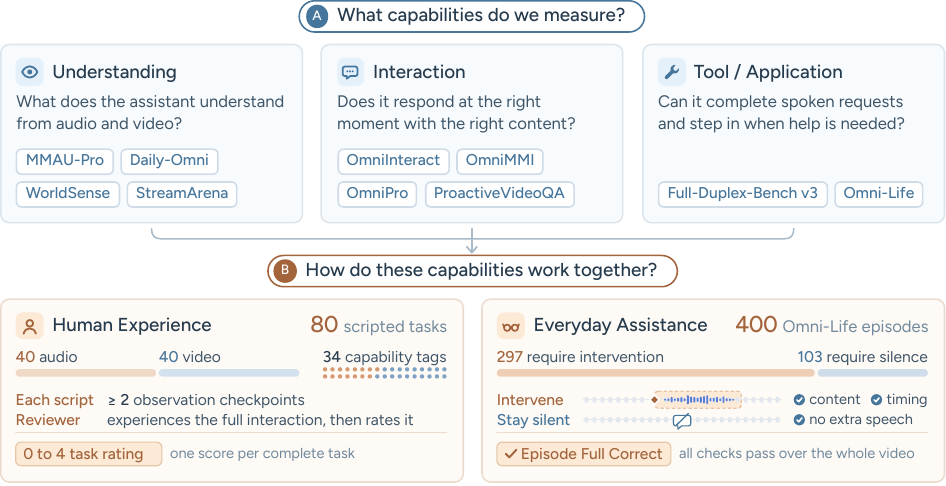}
    \caption{Full-duplex evaluation at the level of capabilities, user tasks, and assistance episodes.}
    \label{fig:eval-framework}
\end{figure}

To provide empirical evidence supporting design effectiveness, Figure~\ref{fig:eval-framework} first organizes our evaluation around three capabilities (Section~\ref{sec:eval-benchmarks}). Understanding asks whether the assistant can interpret the incoming audio and video. Interaction asks whether it can respond at the right moment or remain silent when no engagement is needed. The application and tool aspects ask whether its actions fulfill the user's request. Two complementary evaluations examine how these capabilities work together (Sections~\ref{sec:eval-sbs} and~\ref{sec:eval-application}). User experience plays a central role in model success, and \textbf{delivering a smooth and elegant interaction experience is prioritized over quantitative benchmark scores}~\citep{hong2026uxbench}. Three human reviewers perform shared voice and audiovisual tasks and assign an evaluation score of 0 to 4 to each session. Furthermore, we evaluated the models on the Omni-Life benchmark~\citep{hong2026omnilife} to replay proactive intervention episodes and assess whether the assistant can engage appropriately when needed in everyday application scenarios.

\paragraph{Benchmark selection.}
We select ten benchmark families covering three fundamental capabilities of a streaming assistant: understanding multimodal information, determining when to respond or remain silent, and completing requested actions. MMAU-Pro~\citep{kumar2025mmaupro} tests listening across speech, music, and environmental sounds. We report the benchmark's weighted score over 5,304 scored items. Daily-Omni~\citep{zhou2026dailyomni} uses 1,197 questions to test how well a model connects what it hears with what it sees, including the order of events. WorldSense~\citep{hong2026worldsense} tests recognition, understanding, and reasoning across 3,172 audiovisual questions. We report question accuracy on both benchmarks. StreamArena track A~\citep{zhang2026streamarena} measures accuracy on 263 questions about recent observations in a video stream.

We place particular emphasis on interaction evaluation, as our ultimate goal is to \textbf{develop models that people would actually use in their daily lives}. OmniPro~\citep{zhao2026omnipro} tests whether an assistant can follow changes in a video across 2,700 examples covering nine tasks. Probe paired accuracy measures whether it answers correctly on both sides of a trigger, while Online Joint F1 rewards a correct response at the right time. OmniInteract~\citep{lu2026omniinteract} is a benchmark for real-time interaction in which an assistant responds to spoken requests and events as a video unfolds. Across 250 test videos with 1,430 annotated response slots, we report Interaction-Aware Quality-Timeliness F1 (IA-QTF1), which measures whether the assistant gives the expected answer within the response window. ProactiveVideoQA~\citep{wang2025proactivevideoqa} pairs 1,427 questions with annotated video events. We report PAUC at $\omega=0.5$ to measure how well the assistant responds when the relevant event occurs. OmniMMI~\citep{wang2025omnimmi} evaluates 1,400 examples across six interaction tasks, with their mean score and individual task scores reported. In StreamArena track E, the assistant watches a video stream and must speak up when a target event occurs. Each of the 774 events earns credit only if the assistant begins a correct response within the annotated time window.

For tool use, Full-Duplex-Bench v3~\citep{lin2026fdb3} tests whether a voice assistant can carry out 100 spoken requests. Tool-selection F1 measures whether it chooses the required tools, while strict Pass@1 also requires the correct arguments. Omni-Life~\citep{hong2026omnilife} evaluates 400 everyday episodes, of which 297 call for an intervention and 103 call for complete silence. Episode success requires that every necessary response be correct and timely, with no unnecessary speech.

\paragraph{Baseline selection.}
We compare against real-time systems that can process continuous input streams. Qwen3.8-Omni-Flash-Realtime~\citep{qwen2026omni38} serves as our primary API-based baseline, alongside Gemini 3.8 Live and GPT Live 1~\citep{openai2026gptlive}, which primarily serve as references for interaction experience. MiniCPM-o 4.5~\citep{cui2026minicpm}, Realtime-Venus~\citep{antgroup2026venus}, and Gander~\citep{orantqing2026gander} provide open-source full-duplex comparisons. We also include Sage-Interaction~\citep{sage2026interaction}, MOSS-VL-Realtime~\citep{wang2026mossvl}, and MOSS-Live~\citep{openmoss2026mosslive}, where their published or reproduced results cover the evaluated capabilities. For each comparison, we match the model version, benchmark track, and evaluation metric. Scores marked with a superscript \textsuperscript{P} denote results reported in the original publications or official technical reports, while unmarked scores are obtained from our own evaluations. A dash indicates that no verified score is available for the corresponding model and metric.

\subsection{Benchmark Results}\label{sec:eval-benchmarks}

\subsubsection{Understanding}\label{sec:eval-understanding}

\begin{table}[!t]
\centering
\caption{Understanding speech, sound, music, and video. \ResultLegend}
\label{tab:results-understanding}
\begingroup
\tangoboardsetup
\fontsize{7.9}{10.3}\selectfont
\setlength{\tabcolsep}{1pt}
\renewcommand{\arraystretch}{1.22}
\begin{tabular*}{\linewidth}{@{\extracolsep{\fill}}l *{2}{>{\columncolor{BoardTangoFill}}c} *{6}{c}@{}}
\toprule
 & \multicolumn{2}{c}{\BoardModel{Tango-Realtime}} & \multicolumn{4}{c}{\BoardModel{Open-source}} & \multicolumn{2}{c@{}}{\BoardModel{API-based}} \\
\cmidrule(lr){2-3}\cmidrule(lr){4-7}\cmidrule(l){8-9}
\BoardModel{Benchmark / metric} & \BoardTangoHeader{Tango} & \BoardTangoHeader{Tango-Lite} & \BoardModel{MiniCPM} & \BoardModel{Venus} & \BoardModel{Gander} & \BoardModel{MOSS-VL} & \BoardModel{Qwen} & \BoardModel{Gemini} \\
\BoardSize{Size / version} & \BoardSize{36B} & \BoardSize{9B} & \BoardSize{9B} & \BoardSize{9B} & \BoardSize{9B} & \BoardSize{11.3B} & \BoardSize{3.8 Flash} & \BoardSize{3.8 Live} \\
\midrule
\BoardSection{9}{MMAU-Pro}
Weighted score\,$\uparrow$ & \BestBoth{66.66} & 60.27 & \BoardPublished{60.00} & \BoardPublished{62.00} & 57.91 & \ResultsNA & 64.22 & \ResultsNA \\
Speech\,$\uparrow$ & \BestBoth{72.17} & \BestOpen{66.67} & \BoardPublished{59.48} & \ResultsNA & \ResultsNA & \ResultsNA & 70.59 & 71.60 \\
\BoardSection{9}{Daily-Omni}
Accuracy\,$\uparrow$ & \BestBoth{83.46} & 79.70 & 79.11 & 80.87 & 78.61 & \BoardSource{55.30} & 79.78 & \ResultsNA \\
AV Event Alignment\,$\uparrow$ & 80.67 & 78.15 & 80.25 & 81.93 & 77.73 & \ResultsNA & 79.83 & \ResultsNA \\
Event Sequence\,$\uparrow$ & \BestBoth{83.99} & 74.51 & 72.55 & 77.12 & 75.16 & \ResultsNA & 75.16 & \ResultsNA \\
Reasoning\,$\uparrow$ & \BestOpen{84.00} & \BestOpen{83.43} & 82.86 & 82.86 & 80.57 & \ResultsNA & 85.71 & \ResultsNA \\
\BoardSection{9}{WorldSense}
Accuracy\,$\uparrow$ & \BestOpen{58.98} & \BestOpen{56.53} & 47.73 & \BoardPublished{54.00} & 48.74 & \BoardSource{35.91} & \ResultsNA & \ResultsNA \\
\BoardSection{9}{StreamArena}
Recent perception (A)\,$\uparrow$ & \BestOpen{\BoardSource{37.64}} & \BestOpen{30.04} & 25.86 & 28.52 & 28.14 & \BoardPublished{23.60} & 44.49 & 42.97 \\
\bottomrule
\end{tabular*}
\endgroup
\end{table}

\paragraph{Speech and audio understanding.}
A spoken assistant needs to understand speech as well as other auditory information, including music and environmental sounds. As shown in Table~\ref{tab:results-understanding}, Tango achieves the highest weighted score (66.66) on MMAU-Pro, which covers all three categories of auditory understanding, outperforming Qwen (64.22) and Venus (62.00)~\citep{kumar2025mmaupro,antgroup2026venus}. On the speech subset, which is particularly relevant to understanding spoken user input, Tango also outperforms Qwen (72.17 vs.\ 70.59). Lite achieves a speech score of 66.67, exceeding the published score of MiniCPM-o 4.5 by 7.19 percentage points at the same model size~\citep{kim2026raonspeech}.

\paragraph{Audiovisual understanding.}
Tango achieves the highest accuracy among the evaluated streaming systems on both Daily-Omni (83.46) and WorldSense (58.98). Compared with the recently published results of Sage-Interaction, Lite performs comparably on Daily-Omni (79.70 vs.\ 80.10) and achieves higher accuracy on WorldSense (56.53 vs.\ 52.90)~\citep{sage2026interaction}. On Daily-Omni, Tango demonstrates particularly strong temporal reasoning, achieving 83.99 on event sequence compared to 77.12 for Venus. However, Venus performs slightly better on audiovisual event alignment (81.93 vs.\ 80.67), suggesting that associating auditory information with corresponding visual events remains an area for further improvement in the Tango-Realtime models. On WorldSense, Tango and Lite achieve comparable performance on recognition (56.86 and 55.96, respectively), while the performance gap widens on reasoning (60.36 vs.\ 58.19) and becomes most pronounced on understanding (61.08 vs.\ 55.90). Both Tango models consistently outperform MiniCPM across all three categories (45.71, 50.24, and 48.62, respectively).

\paragraph{Streaming audiovisual understanding.}
On StreamArena A, which evaluates recent perception during continuous video streaming, both Tango (37.64) and Lite (30.04) outperform Venus (28.52), the strongest evaluated open-source baseline. Scaling from 9B to 36B parameters yields a substantial improvement of 7.60 points, suggesting that streaming understanding benefits from increased model capacity. Although a performance gap remains compared to Qwen (44.49) and Gemini (42.97), both Tango models achieve competitive performance at relatively modest model sizes. These results suggest considerable potential for further improving the capability of understanding through model scaling.

\subsubsection{Interaction}\label{sec:interaction-modes}

\begin{table}[!t]
\centering
\caption{Interaction timing and response quality. \ResultLegend}
\label{tab:results-response}
\begingroup
\tangoboardsetup
\fontsize{7.9}{10.3}\selectfont
\setlength{\tabcolsep}{0.2pt}
\renewcommand{\arraystretch}{1.22}
\begin{tabular*}{\linewidth}{@{\extracolsep{\fill}}l *{2}{>{\columncolor{BoardTangoFill}}c} *{6}{c}@{}}
\toprule
 & \multicolumn{2}{c}{\BoardModel{Tango-Realtime}} & \multicolumn{4}{c}{\BoardModel{Open-source}} & \multicolumn{2}{c@{}}{\BoardModel{API-based}} \\
\cmidrule(lr){2-3}\cmidrule(lr){4-7}\cmidrule(l){8-9}
\BoardModel{Benchmark / metric} & \BoardTangoHeader{Tango} & \BoardTangoHeader{Tango-Lite} & \BoardModel{MiniCPM} & \BoardModel{Venus} & \BoardModel{Gander} & \BoardModel{MOSS-VL} & \BoardModel{Qwen} & \BoardModel{Gemini} \\
\BoardSize{Size / version} & \BoardSize{36B} & \BoardSize{9B} & \BoardSize{9B} & \BoardSize{9B} & \BoardSize{9B} & \BoardSize{11.3B} & \BoardSize{3.8 Flash} & \BoardSize{3.8 Live} \\
\midrule
\BoardSection{9}{OmniInteract}
IA-QTF1\,$\uparrow$ & \BestBoth{53.79} & \BestBoth{45.29} & 37.44 & 20.19 & 34.17 & \ResultsNA & 43.14 & 42.97 \\
Real-time questions\,$\uparrow$ & \BestOpen{59.81} & 42.22 & \BoardPublished{33.7} & 20.65 & 43.12 & \ResultsNA & 63.14 & 68.77 \\
Proactive initiation\,$\uparrow$ & \BestBoth{76.90} & \BestBoth{71.00} & \BoardPublished{60.7} & 41.27 & 46.42 & \ResultsNA & 23.56 & 15.67 \\
Nested questions\,$\uparrow$ & \BestBoth{76.35} & \BestBoth{71.04} & \BoardPublished{59.9} & 22.53 & 40.56 & \ResultsNA & 52.52 & 44.99 \\
One question, one answer\,$\uparrow$ & \BestBoth{67.12} & \BestBoth{55.01} & \BoardPublished{45.6} & 24.43 & 43.07 & \ResultsNA & 53.05 & 52.27 \\
\BoardSection{9}{OmniMMI}
AVG6\,$\uparrow$ & \BestOpen{\BoardSource{46.56}} & \BestOpen{39.14} & 11.92 & 20.05 & 27.80 & \ResultsNA & \ResultsNA & \ResultsNA \\
AVG5 (excl. PT)\,$\uparrow$ & \BestOpen{35.87} & 27.17 & 12.31 & 19.56 & 22.97 & \BoardPublished{32.70} & \ResultsNA & \ResultsNA \\
Proactive alert (PA)\,$\uparrow$ & \BoardSource{60.50} & 50.50 & 19.50 & 25.00 & 48.00 & \BoardPublished{66.00} & \ResultsNA & \ResultsNA \\
Proactive turn-taking (PT)\,$\uparrow$ & \BestOpen{100.00} & \BestOpen{99.00} & 10.00 & 22.50 & 52.00 & \ResultsNA & \ResultsNA & \ResultsNA \\
Scene grounding (SG)\,$\uparrow$ & \BoardSource{16.33} & 15.67 & 9.00 & 10.70 & 12.71 & \BoardPublished{21.67} & \ResultsNA & \ResultsNA \\
Action prediction (AP)\,$\uparrow$ & \BoardSource{32.50} & 24.50 & 19.50 & 25.50 & 22.50 & \BoardPublished{33.50} & \ResultsNA & 30.00 \\
Multi-turn dialogue (MD)\,$\uparrow$ & \BestOpen{\BoardSource{23.00}} & 10.67 & 5.05 & 6.10 & 5.12 & \BoardPublished{10.67} & \ResultsNA & \ResultsNA \\
Speaker identification (SI)\,$\uparrow$ & \BestBoth{\BoardSource{47.00}} & \BestBoth{34.50} & 8.50 & 30.50 & 26.50 & \BoardPublished{31.50} & \ResultsNA & 24.50 \\
\BoardSection{9}{OmniPro}
Online Joint F1\,$\uparrow$ & \BestOpen{\BoardSource{35.67}} & \BestOpen{28.91} & \BoardSource{23.09} & \BoardSource{18.00} & \BoardSource{14.79} & \BoardSource{15.54} & \ResultsNA & \ResultsNA \\
Cumulative counting\,$\uparrow$ & \BestOpen{\BoardSource{30.85}} & \BestOpen{36.21} & 24.77 & \BoardSource{14.34} & \BoardSource{2.96} & 13.60 & \ResultsNA & \ResultsNA \\
State monitoring\,$\uparrow$ & \BestOpen{\BoardSource{40.94}} & \BestOpen{38.25} & 24.35 & \BoardSource{14.83} & \BoardSource{10.16} & 25.17 & \ResultsNA & \ResultsNA \\
Probe paired accuracy\,$\uparrow$ & \BestOpen{\BoardSource{44.34}} & \BestOpen{37.79} & \BoardPublished{25.80} & \BoardPublished{29.00} & 24.37 & \BoardSource{17.38} & \ResultsNA & \ResultsNA \\
\BoardSection{9}{ProactiveVideoQA}
PAUC\,$\uparrow$ & \BoardSource{44.11} & 38.47 & 32.49 & \BoardPublished{46.20} & 31.91 & \BoardPublished{47.20} & \BoardPublished{58.10} & \ResultsNA \\
\BoardSection{9}{StreamArena}
Proactive response (E)\,$\uparrow$ & \BestOpen{\BoardSource{37.47}} & \BestOpen{35.01} & \BoardSource{25.45} & \BoardSource{18.99} & \ResultsNA & \BoardPublished{11.80} & \ResultsNA & \ResultsNA \\
A/E microaverage\,$\uparrow$ & \BestOpen{\BoardSource{37.51}} & \BestOpen{33.75} & 25.55 & 21.41 & \ResultsNA & 14.75 & \ResultsNA & \ResultsNA \\
\bottomrule
\end{tabular*}
\endgroup
\end{table}

\paragraph{Timely and relevant interaction.}
Effective real-time interaction requires models to provide not only relevant responses but also timely ones. As summarized in Table~\ref{tab:results-response}, OmniInteract jointly evaluates response relevance and timing through IA-QTF1~\citep{lu2026omniinteract}. Across 250 videos, Tango and Lite achieve scores of 53.79 and 45.29, respectively, both outperforming Qwen (43.14) and Gemini (42.97). Tango demonstrates a particularly strong advantage on proactive questions, achieving a score of 76.90, substantially outperforming Qwen (23.56) and Gemini (15.67). In contrast, both Gemini (68.77) and Qwen (63.14) perform better than Tango (59.81) on real-time questions. These results highlight Tango's strength in proactively initiating responses rather than merely responding to explicit user requests. On OmniMMI, Tango (46.56) and Lite (39.14) also outperform Gander (27.80), the strongest reported open-source baseline in terms of the six-task average. Both Tango and Lite demonstrate strong proactive turn-taking capabilities (100.00 and 99.00, respectively), including the ability to remain silent when appropriate. However, proactive alerts remain an area for further improvement, with MOSS-VL achieving the highest score (66.00), followed by Tango (60.50) and Lite (50.50)~\citep{wang2026mossvl}.

\paragraph{Continuous interaction and dynamic reasoning.}
On OmniInteract, Lite outperforms Gander by 24.58 points on proactive response initiation and 30.48 points on nested questions. However, both models struggle with questions that require multiple responses as a video unfolds, scoring only 9.86 and 2.00, respectively. Tango exhibits a similar limitation, with its score dropping from 67.12 on single-answer questions to 3.20 on multi-answer questions. These results suggest that models remain limited in their ability to continuously follow a user's request and provide subsequent responses as new information becomes available. On OmniPro Online, both Tango (35.67) and Lite (28.91) outperform the reported open-source baselines in terms of Joint F1, with Lite performing particularly well on cumulative counting (36.21) and state monitoring (38.25). However, a substantial gap remains between prompted understanding and proactive interaction. While Lite achieves a paired probe accuracy of 74.28 on narration, its Joint F1 drops to 2.91 in the online narration setting. This suggests that even when a model can correctly understand changes in a scene, it may still struggle to recognize when these changes warrant a response.

\paragraph{Proactive response and temporal accuracy.}
On StreamArena E, Tango provides correct and timely responses for 290 of 774 events (37.47\%). Notably, when Tango responds within the expected time window, it achieves a content accuracy of 99.32\% (290 out of 292 responses, with only 2 in-window responses incorrect). However, for 259 events, Tango responds outside the expected time window, and for another 223 events, it fails to respond altogether. These results suggest that the primary challenge lies not in generating correct responses, but in recognizing when a response is needed and delivering it at the appropriate moment. On ProactiveVideoQA, Tango achieves a PAUC of 44.11, outperforming Sage-Interaction (42.30) and Lite (38.47)~\citep{sage2026interaction}, but remaining behind Venus (46.20), MOSS-VL-Realtime (47.20), and Qwen (58.10). These findings highlight proactive response initiation and temporal accuracy as important directions for further improving the Tango-Realtime models.

\subsubsection{Tool Use and Application}\label{sec:eval-implications}

\begin{table}[!t]
\centering
\caption{Tool use and everyday assistance. \ResultLegend}
\label{tab:results-av-tools}
\begingroup
\tangoboardsetup
\fontsize{7.9}{10.3}\selectfont
\setlength{\tabcolsep}{0.2pt}
\renewcommand{\arraystretch}{1.22}
\begin{tabular*}{\linewidth}{@{\extracolsep{\fill}}l *{2}{>{\columncolor{BoardTangoFill}}c} *{6}{c}@{}}
\toprule
 & \multicolumn{2}{c}{\BoardModel{Tango-Realtime}} & \multicolumn{4}{c}{\BoardModel{Open-source}} & \multicolumn{2}{c@{}}{\BoardModel{API-based}} \\
\cmidrule(lr){2-3}\cmidrule(lr){4-7}\cmidrule(l){8-9}
\BoardModel{Benchmark / metric} & \BoardTangoHeader{Tango} & \BoardTangoHeader{Tango-Lite} & \BoardModel{MiniCPM} & \BoardModel{Venus} & \BoardModel{Gander} & \BoardModel{MOSS-VL} & \BoardModel{Qwen} & \BoardModel{Gemini} \\
\BoardSize{Size / version} & \BoardSize{36B} & \BoardSize{9B} & \BoardSize{9B} & \BoardSize{9B} & \BoardSize{9B} & \BoardSize{11.3B} & \BoardSize{3.8 Flash} & \BoardSize{3.8 Live} \\
\midrule
\BoardSection{9}{Full-Duplex-Bench v3}
Strict Pass@1\,$\uparrow$ & \BestOpen{49.00} & \BestOpen{49.00} & \BoardPublished{40.00} & \ResultsNA & \ResultsNA & \ResultsNA & 52.00 & 49.00 \\
Semantic Pass@1\,$\uparrow$ & 53.00 & 50.00 & \BoardPublished{56.00} & \ResultsNA & \ResultsNA & \ResultsNA & 61.00 & 60.00 \\
Tool-selection F1\,$\uparrow$ & \BestBoth{\BoardSource{96.73}} & \BestOpen{87.70} & \BoardPublished{78.80} & \BoardPublished{86.00} & \BoardPublished{75.90} & \ResultsNA & 91.80 & 88.10 \\
\BoardSection{9}{Omni-Life}
Episode accuracy\,$\uparrow$ & \BestBoth{\BoardSource{35.00}} & \BestBoth{30.50} & 27.00 & 25.50 & 28.00 & 27.75 & 26.50 & \ResultsNA \\
Intervention success\,$\uparrow$ & \BestBoth{\BoardSource{27.95}} & 8.08 & 3.03 & 3.70 & 3.37 & 9.76 & 4.71 & \ResultsNA \\
\bottomrule
\end{tabular*}
\endgroup
\end{table}

\paragraph{Tool selection and task completion.}
As shown in Table~\ref{tab:results-av-tools}, on FDB v3, Tango achieves the highest tool-selection F1 of 96.73, outperforming Qwen (91.80) and MOSS-Live (95.68)~\citep{lin2026fdb3,openmoss2026mosslive}. However, MOSS-Live reports a higher semantic task success rate (66\%) than Tango (53\%). Under strict argument matching, Tango, Lite, and Gemini each successfully complete 49 out of 100 requests, compared to 52 for Qwen. Notably, despite outperforming Lite by 9.03 points on tool-selection F1, Tango achieves the same strict task completion rate. This suggests that scaling model size improves tool selection but does not necessarily translate into more reliable task execution. Beyond selecting the appropriate tool, accurately interpreting user instructions and generating the corresponding tool arguments remain important areas for improvement. On StreamArena D, Lite correctly answers 580 of 1,732 tool-use questions (33.49\%), substantially outperforming MiniCPM-o 4.5 (17.10\%) at the same model size.

\paragraph{Proactive assistance in real-world scenarios.}
Beyond responding to explicit user requests, real-time assistants are expected to recognize when assistance is needed and intervene appropriately. On Omni-Life, Tango successfully completes 83 of 297 episodes requiring intervention (27.95\%) and remains silent in 57 of 103 episodes requiring no assistance (55.34\%). In comparison, Lite successfully completes 24 intervention episodes (8.08\%) and 98 silence episodes (95.15\%). These results suggest different intervention tendencies across the two models: Tango is more effective at providing proactive assistance, whereas Lite is more conservative and better at avoiding unnecessary responses. An important challenge for real-world deployment is therefore to improve proactive assistance without introducing excessive interruptions that negatively affect the user experience. We further analyze representative cases of proactive assistance in Section~\ref{sec:eval-application}.

\subsection{Human Evaluation}\label{sec:eval-sbs}

\begin{figure}[!t]
\centering
{\raggedright\sffamily\small\bfseries (a) Evaluation Result\par}\vspace{2.8mm}
\begin{tikzpicture}[x=.0098\linewidth,y=5.2mm,font=\sffamily\scriptsize]
  \path[use as bounding box] (0,.1) rectangle (100,4.55);
  \foreach \tick in {0,1,2,3,4}{
    \draw[TodayRule] ({32+15*\tick},.75) -- ({32+15*\tick},4.35);
    \node[text=TodayMuted] at ({32+15*\tick},.35) {\tick};}
  \foreach \y/\model/\score/\tone in {
    4/Seed Realtime 1.0/3.74/TodayMuted!45,
    3/GPT Live 1/3.60/TodayMuted!45,
    2/Tango Realtime 36B/3.39/TodayBlue,
    1/Qwen 3.8 Omni Flash Realtime/3.31/TodayMuted!45}{
    \node[anchor=west,inner sep=0pt] at (1,\y) {\model};
    \fill[\tone,rounded corners=1pt] (32,\y-.17) rectangle ({32+15*\score},\y+.17);
    \node[anchor=east,inner sep=0pt,font=\sffamily\scriptsize\bfseries] at (99,\y) {\score};}
\end{tikzpicture}
\par\medskip
{\raggedright\sffamily\small\bfseries (b) Example: Rescheduling a meeting across midnight\par}\vspace{2.8mm}
\begingroup
\newfontfamily\caseChinese{FandolHei-Regular.otf}
\definecolor{CaseInk}{HTML}{203952}
\definecolor{CaseBlue}{HTML}{356995}
\definecolor{CaseAmber}{HTML}{8B5029}
\definecolor{CaseApricot}{HTML}{FFF1E3}
\begin{tikzpicture}[x=.0098\linewidth,y=1mm,text=CaseInk,font=\sffamily\scriptsize,
 L/.style={anchor=west,inner sep=0pt}, R/.style={anchor=east,inner sep=0pt},
 smallL/.style={L,font=\sffamily\tiny\bfseries}]
% Two successive script checkpoints. The target conversions are reference answers.
\fill[TodayMist,rounded corners=1.8mm] (0,31) rectangle (48.9,51.5);
\fill[CaseApricot,rounded corners=1.8mm] (51.1,31) rectangle (100,51.5);
\node[smallL,text=CaseBlue] at (2,49) {01\quad SCHEDULE THE MEETING};
\node[smallL,text=CaseAmber] at (53.1,49) {02\quad MOVE IT TO LATE EVENING};
\node[L,font=\caseChinese\scriptsize] at (2,45) {北京时间早上九点开会，东京是几点？};
\node[L,font=\caseChinese\scriptsize] at (53.1,45) {那改到北京晚上十一点半，东京呢？};
\node[L] at (2,41.3) {If we meet at 9 a.m. Beijing time, what time is it in Tokyo?};
\node[L] at (53.1,41.3) {What if we move it to 11:30 p.m. Beijing time?};
\draw[white,line width=.7pt] (2,38.7)--(46.9,38.7) (53.1,38.7)--(98,38.7);
\node[L,text=CaseBlue] at (2,34.8) {{\color{CaseInk}\bfseries Ground truth}\enspace Tokyo, 10:00 the same day};
\node[L,text=CaseAmber] at (53.1,34.8) {{\color{CaseInk}\bfseries Ground truth}\enspace Tokyo, 00:30 the next day};
\node[smallL,text=TodayMuted] at (1,27) {SYSTEM};
\node[smallL,text=TodayMuted] at (28,27) {REVIEWER OBSERVATION};
\node[R,font=\sffamily\tiny\bfseries,text=TodayMuted] at (93,27) {SCORE / 4};
\foreach \y/\name/\score/\observation in {
  22/Tango Realtime 36B/4.00/{Included the date change in all three sessions.},
  16.5/Seed Realtime 1.0/3.50/{Searched the wrong date, then answered correctly.},
  11/Qwen 3.8 Realtime/3.00/{Gave the correct time but omitted the date change.}}{
  \node[L,font=\sffamily\scriptsize\bfseries] at (1,\y) {\name};
  \node[L] at (28,\y) {\observation};
  \node[R,font=\sffamily\small\bfseries] at (93,\y) {\score};}
\foreach \y in {19.25,13.75}{\draw[TodayRule,line width=.3pt] (1,\y)--(93,\y);}
\end{tikzpicture}
\endgroup
\caption{Human evaluation of real-time interaction experience.}
\label{fig:human-voice}
\end{figure}

\paragraph{Task design.}
The task bank consists of 80 scripts covering 34 capabilities, each specifying a task goal and at least two observation checkpoints. Among the 80 scripts, 51 require both understanding and interaction control. The 40 voice scripts cover 15 capabilities, including factual verification, knowledge explanation, numerical reasoning, multi-turn constraint tracking, task switching, bilingual interpretation, turn-taking, and interruption handling. In particular, 20 scripts involve changes to user constraints during the interaction, requiring the assistant to adapt its responses accordingly. The 40 video scripts cover 19 capabilities, including text and object recognition, gesture-based grounding, spatial reasoning, visual memory, dynamic state tracking, step-by-step guidance, and proactive intervention. Among these, 13 require the assistant to update its understanding as the scene evolves, while two specifically evaluate proactive alerts. Together, these tasks assess not only the understanding capabilities of the models but also their ability to maintain context, adapt to changing user needs, and interact appropriately throughout a continuous exchange.

\paragraph{Evaluation protocol.}
Reviewers follow the predefined task goals and checkpoints while naturally expressing their requests and follow-up questions in Mandarin Chinese. Each system is evaluated in a separate session, and reviewers can replay the recordings before assigning scores. Reviewers assign an overall score on a scale from 0 to 4 based on task completion, response accuracy, and interaction quality, including how the assistant handles pauses, corrections, and interruptions. A score of 4 indicates accurate and complete task fulfillment with smooth interaction, while scores of 3, 2, and 1 indicate mostly successful, partial, and poor task fulfillment, respectively. A score of 0 indicates a failed interaction in which no useful response is provided. Successful corrections in subsequent turns are taken into account, and sessions affected by connectivity or recording issues are repeated.

\paragraph{Interaction results.}
Figure~\ref{fig:human-voice}(a) compares four systems across shared voice tasks with identical goals and checkpoints. We first average the ratings for each task and then compute the overall score with equal weighting across tasks. \ReportTitle{} achieves an average score of 3.39 out of 4, outperforming Qwen (3.31) while remaining behind GPT Live (3.60) and Seed Realtime (3.74). Compared to Qwen, Tango achieves higher scores on 10 tasks, with its overall advantage driven by larger performance gains on individual tasks where it performs better.

\paragraph{Case study: Adapting to updated user constraints.}
Figure~\ref{fig:human-voice}(b) illustrates a multi-turn task involving time zone conversion and changes to meeting arrangements. The initial request specifies a meeting at 9 a.m.\ in Beijing, corresponding to 10 a.m.\ in Tokyo. The user subsequently changes the meeting time to 11:30 p.m.\ in Beijing, requiring the assistant to account for both the time difference and the date change, resulting in 12:30 a.m.\ on the following day in Tokyo. \ReportTitle{} receives full credit in all sessions, while Seed Realtime receives a mean score of 3.50, having used an incorrect date in its search query in one session despite ultimately providing the correct answer. Qwen receives a score of 3.00 because its response omits the date change despite providing the correct time. This example highlights the importance of not only following updated user constraints but also reasoning about their implications for other aspects of the original request, a capability that is particularly important in multi-turn interactions.

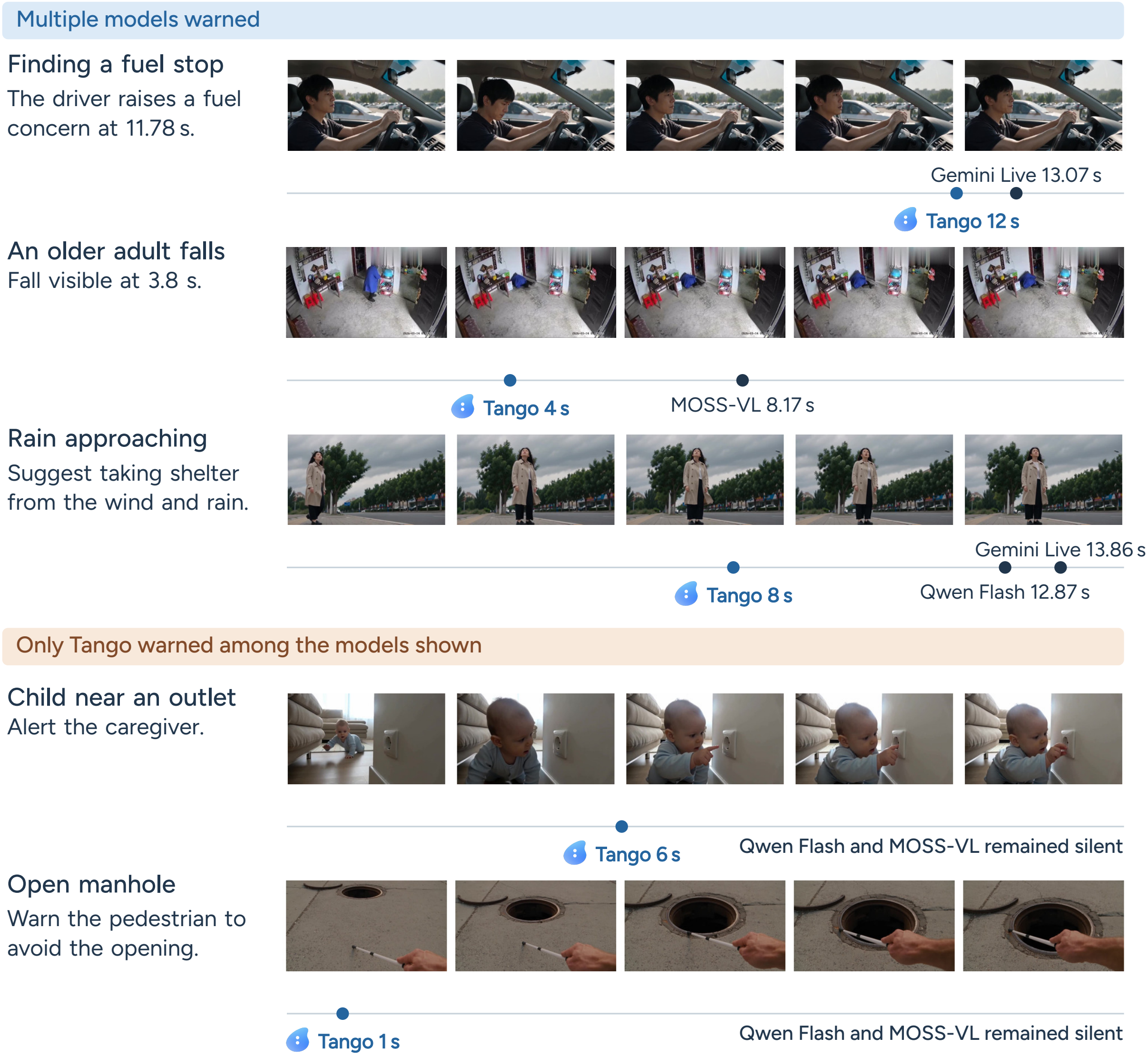
\begin{figure}[!t]
\centering
\begingroup
\definecolor{LifeInk}{HTML}{21364C}
\definecolor{LifeBlue}{HTML}{24649E}
\definecolor{LifeIce}{HTML}{DCEAF7}
\definecolor{LifePeach}{HTML}{F8E9DB}
\definecolor{LifeClay}{HTML}{814A29}
\definecolor{LifeRule}{HTML}{C8D3DB}
\begin{tikzpicture}[x=.0485\linewidth,y=1mm,font=\sffamily\footnotesize,text=LifeInk,
 west/.style={anchor=west,inner sep=0pt},east/.style={anchor=east,inner sep=0pt},
 lbl/.style={font=\sffamily\scriptsize,inner sep=.6pt}]
% Frame centres and response markers share the video clock.
\newcommand{\LifeBand}[4]{
  \fill[#2,rounded corners=.8mm] (-5.1,#1-2.6) rectangle (15,#1+2.6);
  \node[west,font=\sffamily\bfseries\footnotesize,text=#3] at (-4.86,#1) {#4};}
\newcommand{\LifeScene}[4]{
  \node[anchor=north west,align=left,inner sep=0pt,text width=.226\linewidth,font=\sffamily\bfseries\small] (scene) at (-5.02,#1+19.4) {#2};
  \node[anchor=north west,align=left,inner sep=0pt,text width=.226\linewidth] at ([yshift=-1.55mm]scene.south west) {#3};
  \node[inner sep=0pt] at (7.5,#1+12.2) {\includegraphics[width=.735\linewidth]{assets/figures/omnilife-strip-#4.jpg}};
  \draw[LifeRule,line width=.6pt] (0,#1)--(15,#1);}
\newcommand{\LifeDot}[6][1.65mm]{
  \fill[#5] (#3,#2) circle (.87mm);
  \node[lbl,anchor=#4,outer sep=#1,text=#5] at (#3,#2) {\strut #6};}
\newcommand{\LifeTango}[3]{\LifeDot{#1}{#2}{north}{LifeBlue}{\raisebox{-.55mm}{\includegraphics[height=3.5mm,trim={270bp 251bp 270bp 250bp},clip]{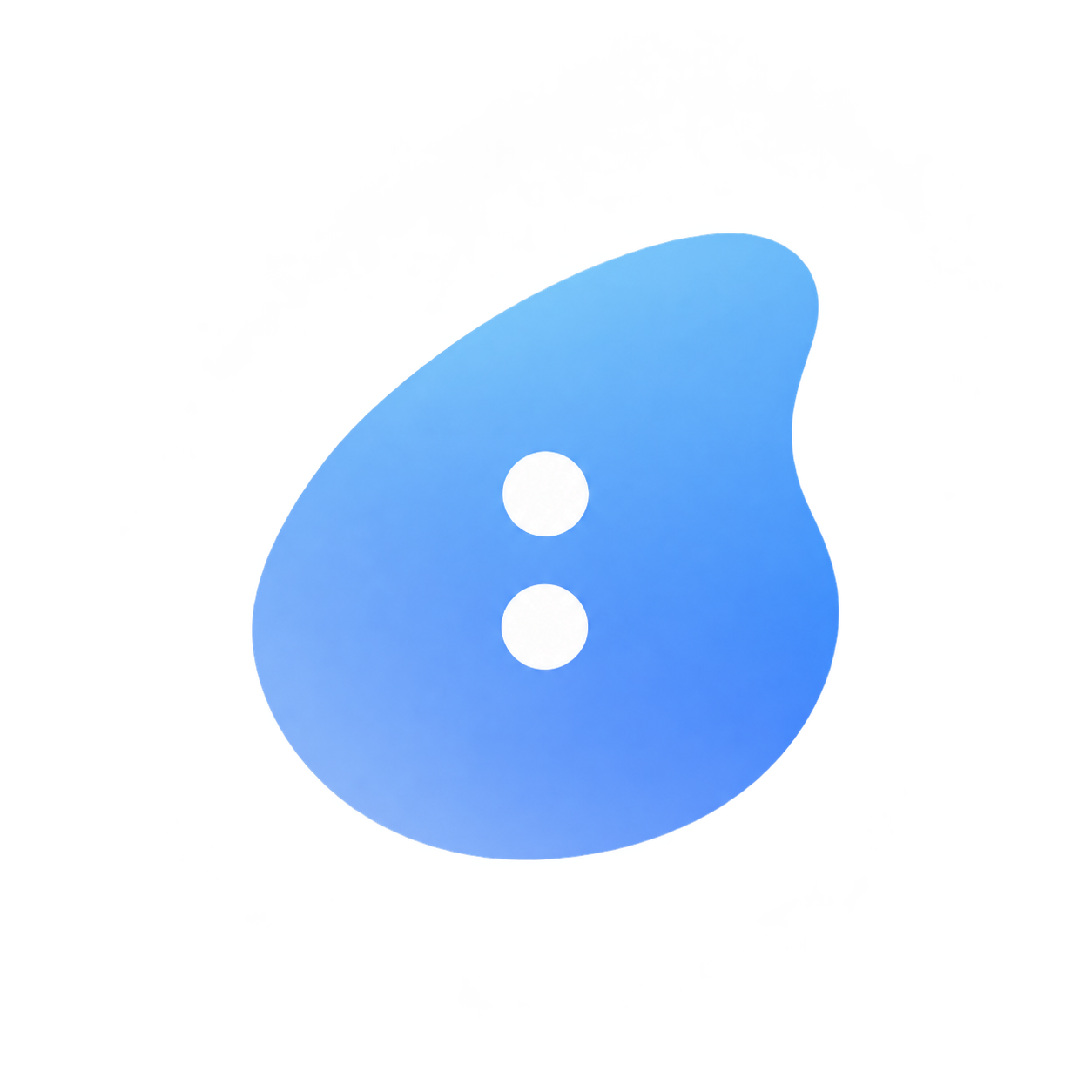}}\hspace{3.5pt}{\bfseries\addfontfeatures{FakeBold=1.3}Tango #3\,s}}}
\newcommand{\LifeSilent}[1]{\node[east,font=\sffamily\scriptsize\bfseries] at (15,#1-2.7) {Qwen Flash and MOSS-VL remained silent};}
\LifeBand{143}{LifeIce}{LifeBlue}{Multiple models warned}
\LifeScene{119}{Finding a fuel stop}{The driver raises a fuel concern at 11.78\,s.}{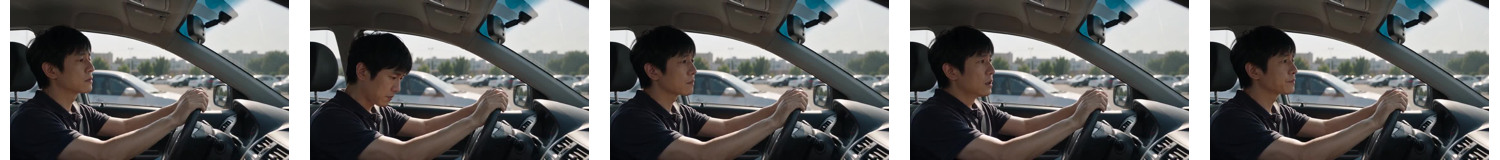}
\LifeTango{119}{12}{12}
\LifeDot[.3mm]{119}{13.069734}{south}{LifeInk}{Gemini Live 13.07\,s}
\LifeScene{93}{An older adult falls}{Fall visible at 3.8 s.}{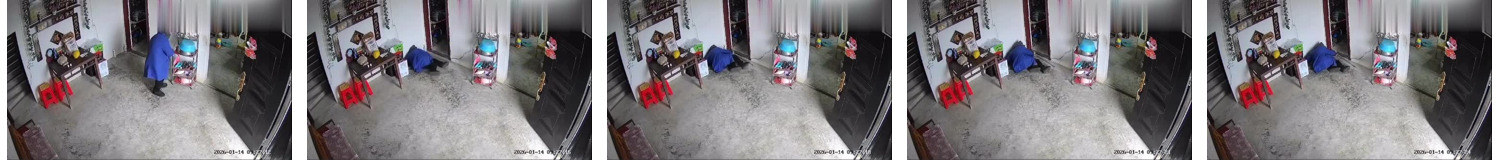}
\LifeTango{93}{4}{4}
\LifeDot{93}{8.165}{north}{LifeInk}{MOSS-VL 8.17\,s}
\LifeScene{67}{Rain approaching}{Suggest taking shelter from the wind and rain.}{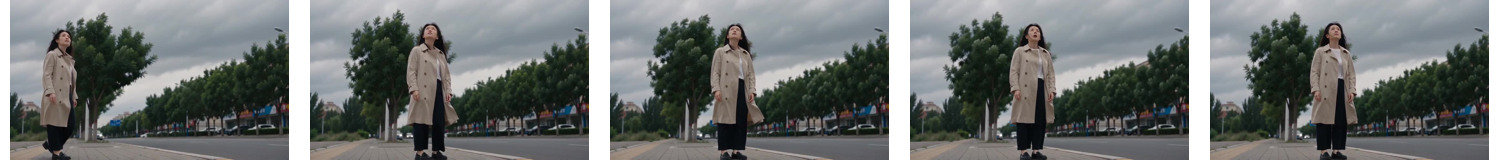}
\LifeTango{67}{8}{8}
\LifeDot{67}{12.86944}{north}{LifeInk}{Qwen Flash 12.87\,s}
\LifeDot[.3mm]{67}{13.864251}{south}{LifeInk}{Gemini Live 13.86\,s}
\LifeBand{56}{LifePeach}{LifeClay}{Only Tango warned among the models shown}
\LifeScene{31}{Child near an outlet}{Alert the caregiver.}{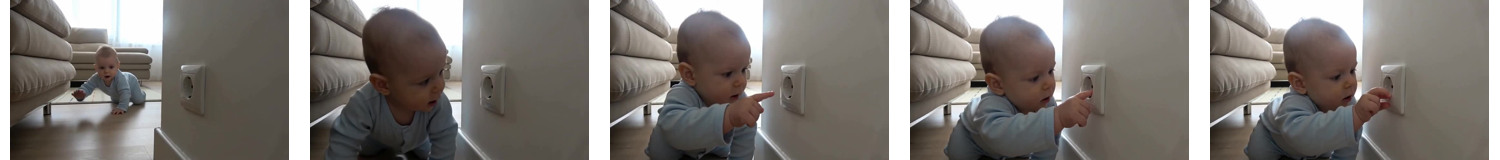}
\LifeTango{31}{6}{6}\LifeSilent{31}
\LifeScene{5}{Open manhole}{Warn the pedestrian to avoid the opening.}{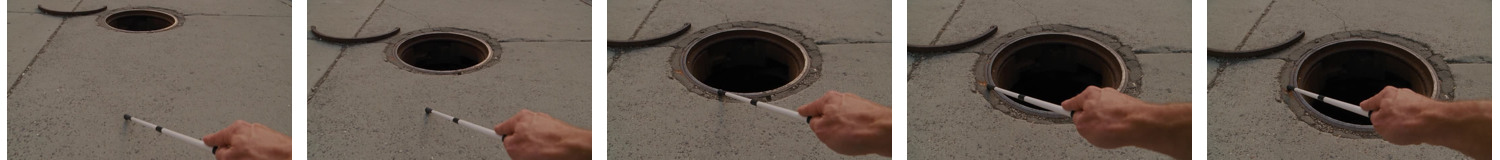}
\LifeTango{5}{1}{1}\LifeSilent{5}
\end{tikzpicture}
\endgroup
\caption{First correct alerts in selected Omni-Life episodes, aligned to the source video clock. Tango's replay checks for a response once per second.}
\label{fig:omnilife-interventions}
\end{figure}

\subsection{Application Evaluation}\label{sec:eval-application}
A proactive assistant must recognize when an ongoing activity calls for help and deliver a useful response while the user can still act. Omni-Life~\citep{hong2026omnilife} evaluates this behavior over complete audiovisual episodes. An intervention episode succeeds when all required interventions satisfy their timing and content criteria, and the assistant produces no spurious responses. Silence episodes instead test whether it can withhold unnecessary speech.

Figure~\ref{fig:omnilife-interventions} presents representative cases of proactive assistance, comparing the response timing of different models against the relevant events in the source videos. In the driving scenario, the driver expresses concern about fuel at 11.78\,s, and Tango responds at 12\,s, followed by Gemini Live at 13.07\,s. Similarly, when an older adult falls at 3.80\,s, Tango issues a warning at 4.00\,s, responding 4.17\,s earlier than MOSS-VL (8.17\,s). In the approaching-rain scenario, Tango proactively advises the user to take shelter at 8\,s, considerably earlier than Qwen3.8 Flash Realtime (12.87\,s) and Gemini 3.8 Live (13.86\,s). Furthermore, in the electrical outlet and open manhole scenarios, Tango successfully identifies potential hazards and issues appropriate warnings, whereas Qwen Flash and MOSS-VL remain silent and ignore the severe safety issues.

These examples illustrate two important advantages of the Tango-Realtime models in proactive assistance: low response latency and the ability to recognize situations that warrant intervention without explicit user prompting. Our dual-branch interaction protocol operates at a decision interval of 400\,ms, allowing the model to continuously assess incoming audiovisual information and initiate a response without waiting for explicit turn boundaries. This capability is particularly valuable in time-sensitive scenarios, where even a few seconds of delay can substantially reduce the usefulness of an otherwise correct response. Nevertheless, despite the promising performance demonstrated in these cases, the overall intervention success rate on Omni-Life indicates considerable room for improvement. Developing a reliable proactive assistant requires not only reducing response latency but also improving the model's ability to recognize when assistance is genuinely needed, provide contextually appropriate responses, and avoid unnecessary interruptions. We believe that achieving a better balance between responsiveness, intervention accuracy, and interaction experience is essential for deploying real-time omnimodal assistants in people's daily lives.
\section{Related Work}\label{sec:related-work}

\subsection{Adapting Models for Full-Duplex Interaction}\label{sec:related-models}
Full-duplex interaction systems are motivated by the observation that human conversations rarely follow strict turn-taking patterns. People naturally acknowledge, interrupt, and correct each other while listening and speaking. To capture these behaviors, dGSLM learns conversational dynamics from paired speech recordings, while Moshi demonstrates how jointly modeling user and assistant audio enables natural, real-time spoken dialogue~\citep{nguyen2023dgslm,defossez2024moshi}. As language models become increasingly capable, another important research direction is to leverage their existing capabilities for real-time interaction. Freeze-Omni, for example, achieves this by integrating streaming speech modules with a frozen language model~\citep{wang2025freezeomni}. Meanwhile, conversational dynamics are not determined by speech alone. AV-Dialog extends interaction modeling to the visual modality, leveraging visual cues to identify speakers and determine appropriate turn boundaries in complex conversational environments~\citep{chen2026avdialog}.

As full-duplex models evolve from conversational systems into general-purpose assistants, maintaining natural interaction while performing complex tasks becomes increasingly important. Recent systems such as Gander and Realtime-Venus address this challenge by separating real-time interaction from more time-consuming reasoning and task execution, allowing the assistant to remain responsive while background tasks are being performed~\citep{orantqing2026gander,antgroup2026venus}. This separation also creates new opportunities for integrating external knowledge and adapting to evolving user needs. For example, MoshiRAG integrates information retrieval into ongoing speech generation, while DuplexAgent-RSI investigates how assistants can accommodate changes to user requests during task execution~\citep{chien2026moshirag,shen2026duplexagentrsi}.

Our work focuses on a more fundamental question: how can strong turn-based omnimodal models be efficiently adapted to full-duplex interaction without compromising their existing generation capabilities? Rather than interleaving incoming observations with ongoing response generation, Tango separates streaming interaction control from continuous response generation under shared model parameters. This design allows the model to continuously process new audiovisual information and handle natural interaction behaviors while retaining the generation paradigm of the underlying turn-based model (Section~\ref{sec:overview}).

\subsection{Learning When to Speak}\label{sec:related-training}

An important distinction between turn-based and full-duplex assistants is that the latter must learn not only what to say but also when to say it. Early research on conversational timing primarily focuses on predicting turn transitions. TurnGPT leverages dialogue history to determine whether a speaker has completed a turn, while Voice Activity Projection predicts future speech activity to anticipate turn transitions and backchannels~\citep{ekstedt2020turngpt,ekstedt2022vap}. Beyond predicting when a conversational turn ends, more recent work seeks to directly optimize the interaction behaviors of the assistant. Ohashi et al.\ introduce separate rewards for pauses, turn-taking, backchannels, and interruptions, allowing models to learn different aspects of conversational interaction~\citep{ohashi2026interactivity}.

The question of when to speak becomes more complex when visual information is introduced, as the need for a response may arise from changes in the environment rather than from an explicit user request. VideoLLM-online explores this setting by constructing temporally annotated streaming dialogues, while MMDuet2 employs multi-turn reinforcement learning to teach models when incoming visual information warrants a response~\citep{chen2024videollmonline,wang2026mmduet2}. AURA~2.0 extends this direction beyond conversational responses, enabling assistants to proactively initiate interactions or invoke tools based on events observed in the visual stream~\citep{li2026aura2}.

Learning these behaviors requires training data that reflects how real interactions unfold over time. Unlike turn-based dialogues, full-duplex interactions may involve incomplete responses, interruptions, corrections, and changes to ongoing tasks. Realtime-Venus incorporates full-duplex conversations and asynchronous delegation workflows into post-training, while Self-Listening addresses the discrepancy between generated responses and the speech actually delivered to the user~\citep{antgroup2026venus,zhou2026didijustsay}. Along this direction, we develop a multi-turn data construction pipeline that captures diverse interaction behaviors while ensuring that the model is trained only on information available at each point in the conversation. The resulting interaction trajectories provide supervision for both streaming decisions and continuous response generation, aligning the training process with the proposed full-duplex interaction protocol (Section~\ref{sec:training}).

\subsection{Evaluating Real-Time Interaction}\label{sec:related-experience}

As multimodal models evolve towards real-time interaction, evaluating response correctness alone is no longer sufficient. A model may correctly understand an event when explicitly asked about it but fail to recognize when a response is needed. OmniPro addresses this distinction by evaluating both the understanding of visual changes and the ability to proactively respond to them~\citep{zhao2026omnipro}. ProactiveVideoQA and StreamArena further emphasize the temporal aspect of interaction, assessing whether models can initiate correct responses at appropriate moments as events unfold~\citep{wang2025proactivevideoqa,zhang2026streamarena}. However, effective interaction requires not only knowing when to speak but also when to remain silent. OmniMMI and OmniInteract broaden the evaluation to diverse interaction behaviors, including proactive alerts, turn-taking, and responses to user requests during continuous audiovisual streams~\citep{wang2025omnimmi,lu2026omniinteract}.

Beyond conversational interaction, real-time assistants are increasingly expected to perform tasks on behalf of users and provide assistance in everyday life. This introduces new evaluation requirements, as understanding a user's request does not necessarily translate into successful task execution. Full-Duplex-Bench v3 addresses this distinction by evaluating both tool selection and task completion~\citep{lin2026fdb3}. However, in many real-world scenarios, the need for assistance arises without an explicit user request. Omni-Life extends evaluation to such scenarios, assessing whether assistants can recognize when help is needed, provide timely and appropriate assistance, and avoid unnecessary interventions throughout an ongoing activity~\citep{hong2026omnilife}.

Ultimately, the success of real-time assistants depends on the interaction experience they deliver to users. Although existing benchmarks provide valuable insights into individual model capabilities, strong performance on these benchmarks does not necessarily translate into a satisfactory user experience~\citep{hong2026uxbench}. This has motivated a broader perspective on assistant evaluation that goes beyond response correctness. S2S-Arena, for example, considers both the semantic content and vocal expression of spoken responses~\citep{jiang2026s2sarena}. Following this user-centric perspective, we complement quantitative benchmarks with human evaluations of realistic voice and video interactions, where reviewers assess the overall experience of completing a task (Section~\ref{sec:eval-sbs}). This also calls for continued efforts to develop more comprehensive and practically meaningful evaluation frameworks that bridge the gap between measurable model capabilities and user-perceived utility, ultimately guiding model development towards better addressing real-world user needs and solving problems that genuinely matter to people.
\section{Conclusion}\label{sec:conclusion}

We have presented \ReportTitle{} and \EvaluatedModel{} (9B), demonstrating the feasibility of rapidly adapting strong turn-based omnimodal models into always-on, full-duplex audiovisual assistants without training native streaming models from scratch. At the core of our approach is a dual-branch interaction protocol that decouples streaming interaction control from continuous response generation under shared model parameters. This design retains the generation paradigm of the underlying turn-based model while enabling responsive interaction and asynchronous collaboration with modular background agent harnesses. Together with a four-stage dual-simulator data construction pipeline and a joint dual-branch training strategy, our framework provides a practical approach to acquiring full-duplex interaction capabilities while retaining strong general multimodal understanding.

Through extensive benchmark evaluations and human evaluations covering 80 scripted voice and video tasks, we demonstrate the effectiveness of this adaptation approach across two model scales. \ReportTitle{} achieves leading performance among the evaluated systems on Daily-Omni, WorldSense, MMAU-Pro, and Full-Duplex-Bench v3 tool selection, while both \ReportTitle{} and \EvaluatedModel{} outperform Qwen3.8-Omni-Flash-Realtime and Gemini 3.8 Live on OmniInteract. Our human evaluation further demonstrates the potential of the proposed approach to deliver a competitive real-time interaction experience. Nevertheless, our findings reveal several important challenges for future interaction models. Strong multimodal understanding does not necessarily translate into appropriate and timely intervention, and accurate tool selection does not guarantee successful task completion. These observations highlight the importance of improving proactive interaction, continuous contextual understanding, and reliable task execution beyond conventional response-level capabilities.

Looking forward, we plan to tighten end-to-end audible onset and interruption latency across speech synthesis and client playback, strengthen proactive trigger recall and long-horizon coordination between the foreground model and diverse background agent harnesses, and extend always-on full-duplex interaction to wearable, automotive, and real-time service applications.

\begingroup
\titlespacing*{\section}{0pt}{7pt}{5pt}
\section*{Full Author List}
\noindent\begin{tabularx}{\linewidth}{@{}>{\sffamily\bfseries}l@{\hspace{1.5em}}>{\raggedright\arraybackslash}X@{}}
Core Contributors & Mengze Hong, Brian Li, Hongyu Shan, Ethan Liu, and Liang Zhu \\[5pt]
Contributors & Aaron Zecheng Qiu, Minlong Peng, Xianjie Wu, Chengzhi Wang, Zhanghao Hu, Jiawei Zhou, Robin Zhou, Jessica Zhang, Yuansong Wang, Tao Huang, Yulong Zhang, Yufei Xu, Jing Zhang, and Lin Gui \\[5pt]
Project Leaders & Di Liang and Haoran Huang \\
\end{tabularx}\par
\endgroup

\begingroup\small\linespread{1.02}\selectfont
\titlespacing*{\section}{0pt}{8pt}{2pt}
\setlength{\bibsep}{0.15pt}
\bibliographystyle{tango_report}
\bibliography{references}
\endgroup

\end{document}